\documentclass[10pt,twocolumn,letterpaper]{article}
\usepackage[T1]{fontenc}
\usepackage{arxiv}
\AtBeginDocument{%
  \newgeometry{textwidth=6.875in,textheight=8.875in,top=1in,
    columnsep=0.3125in,headheight=14pt,headsep=25pt,footskip=30pt}%
}
\usepackage[dvipsnames]{xcolor}
\usepackage{graphicx,amsmath,amssymb,booktabs,xspace}
\usepackage[numbers,sort&compress]{natbib}
\usepackage{chapterbib}
\usepackage[format=plain,labelformat=simple,labelsep=period,font=small]{caption}
\usepackage[font=footnotesize,skip=3pt,subrefformat=parens]{subcaption}
\usepackage[shortlabels,inline]{enumitem}
\usepackage[hyphens]{url}
\usepackage{array}
\usepackage{longtable}
\usepackage{multirow}
\usepackage{microtype}
\usepackage{stfloats}
\usepackage{placeins}
\usepackage{float}
\usepackage{afterpage}

\graphicspath{{figures/}}

\newcommand{\sflow}{Scene2Flow}

\newcommand{\waj}{WA-JEPA}
\newcommand{\ind}{\mathbf{1}}

\floatstyle{ruled}
\newfloat{algorithm}{tbp}{loa}
\floatname{algorithm}{Algorithm}
\renewcommand{\thealgorithm}{S\arabic{algorithm}}
\providecommand{\theHalgorithm}{supp.\arabic{algorithm}}
\AtBeginDocument{\crefname{algorithm}{Algorithm}{Algorithms}%
\Crefname{algorithm}{Algorithm}{Algorithms}}
\newcounter{sflowline}
\newenvironment{sflowcode}{%
  \setcounter{sflowline}{0}%
  \renewcommand{\arraystretch}{1.00}%
  \begin{tabular}{@{}r@{\hspace{.5em}}p{\dimexpr\linewidth-2.3em\relax}@{}}%
}{\end{tabular}}
\newcommand{\sline}[2][0]{%
  \stepcounter{sflowline}\thesflowline &%
  \hspace*{#1em}\parbox[t]{\dimexpr\linewidth-#1em\relax}{\raggedright #2}\\%
}

\renewcommand{\thealgorithm}{\arabic{algorithm}}
\renewcommand{\theHalgorithm}{main.\arabic{algorithm}}

\definecolor{preprintblue}{rgb}{0.21,0.49,0.74}
\usepackage[breaklinks,colorlinks,allcolors=preprintblue,hypertexnames=false]{hyperref}
\usepackage[capitalize]{cleveref}

\makeatletter
\renewcommand{\@maketitle}{%
  \begingroup
  \centering
  {\fontsize{14}{16}\selectfont\bfseries\@title\par}%
  \ifx\@author\@empty\else
    \vspace{12pt}%
    {\large\begin{tabular}[t]{c}\@author\end{tabular}\par}%
  \fi
  \vspace{12pt}%
  \endgroup
}
\renewcommand{\@seccntformat}[1]{\csname the#1\endcsname.\enspace}
\makeatother
\renewenvironment{abstract}{%
  \centerline{\large\bfseries Abstract}%
  \vspace{10pt}\noindent\itshape\ignorespaces
}{\par\vspace{5pt}}
\title{Scene2Flow: Evaluating End-to-End Autonomous Driving Beyond the Ego Vehicle}
\author{%
  Yuanbiao Cao\textsuperscript{1,\dag}, Siying Li\textsuperscript{1,\dag},
  Yujia Zhao\textsuperscript{1}, Tong Nie\textsuperscript{1,2},
  Xiaocong Zhao\textsuperscript{1}\\
  Jie Sun\textsuperscript{1}, Peng Hang\textsuperscript{1},
  Jian Sun\textsuperscript{1}, Haotian Shi\textsuperscript{1,*}\\[5pt]
  {\normalsize
    \textsuperscript{1}Tongji University\quad
    \textsuperscript{2}Hong Kong Polytechnic University\quad
    \textsuperscript{\dag}Equal contribution\quad
    \textsuperscript{*}Corresponding author}%
}
\date{}
\begin{document}
\raggedbottom
\twocolumn[{\maketitle}]
\thispagestyle{empty}
\linespread{0.955}\selectfont
\begin{abstract}
In closed-loop driving, end-to-end systems shape not only their future observations but also the behavior of surrounding traffic. Yet existing benchmarks focus primarily on ego-centric measures of task completion, safety, and comfort, leaving their effects on traffic efficiency, kinematic fluctuations, and disturbance evolution insufficiently characterized. We present \sflow{}, a traffic-aware closed-loop evaluation framework that connects visual policy execution with multiscale traffic-impact analysis. Built on a high-fidelity 3D Gaussian Splatting simulator, it combines operationally validated reactive background traffic, unified execution of heterogeneous end-to-end systems, and a matched, phase-aware analysis protocol. This protocol aligns background-vehicle identities and observation windows to quantify local following responses, fleet dynamics, exposure-normalized speed oscillations, and post-collision traffic burden. We evaluate five end-to-end systems across ten scenes spanning five road classes, three traffic-pressure levels, and two longitudinal response models, with additional controlled experiments involving background lane changes. In the main longitudinal-reactor experiments, the tested policies exhibit higher joint ego-change/follower-response rates, larger background acceleration and jerk fluctuations, and higher exposure-normalized speed-oscillation candidate rates than matched rule-based references. Post-collision analysis further reveals excess low-speed and stop time accumulated by surrounding vehicles. \sflow{} extends closed-loop evaluation beyond ego-centric outcomes, enabling systematic diagnosis of the traffic effects induced by end-to-end autonomous driving systems.
\end{abstract}

\section{Introduction}
\label{sec:intro}
Autonomous driving is transitioning toward end-to-end systems that integrate perception, prediction, and planning within learned representations~\cite{codevilla2018conditional,hu2023uniad,jaeger2023hidden}. Open-loop testing evaluates these systems by comparing their predictions with recorded ground truth, without executing the predicted actions~\cite{codevilla2018offline}. Closed-loop testing instead executes successive policy decisions and feeds the resulting observations back into the system, capturing how its actions affect subsequent states and interactions~\cite{caesar2021nuplan,jia2024bench2drive}. In interactive simulation, this feedback extends beyond the ego vehicle: surrounding vehicles influence ego decisions, while ego actions can in turn alter the motion of nearby vehicles. However, conventional evaluation focuses primarily on ego-level task completion, safety, and comfort, leaving these effects on surrounding traffic insufficiently characterized. A comprehensive evaluation should therefore assess both ego performance and the tested system's impact on surrounding traffic dynamics.

\begin{figure*}[t]
\centering
\includegraphics[width=\textwidth]{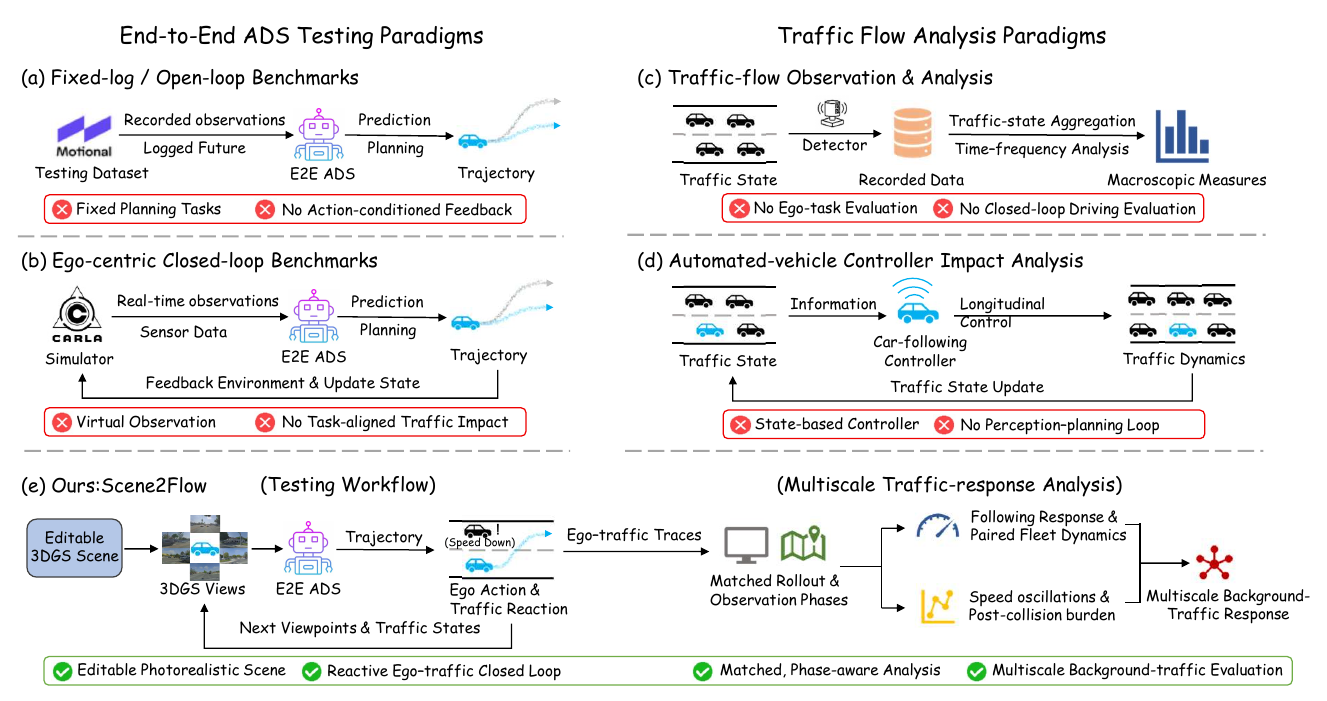}
\caption{\textbf{Comparison of existing evaluation paradigms and Scene2Flow.} Fixed-log benchmarks lack action-conditioned feedback, closed-loop benchmarks primarily evaluate ego outcomes, and traffic-flow analyses omit the visual perception--planning loop. Scene2Flow connects photorealistic closed-loop execution with matched, multiscale traffic-response analysis.}
\label{fig:position}
\end{figure*}

Existing paradigms address different aspects of this evaluation problem but rarely connect them within a unified framework (\cref{fig:position}). Non-reactive evaluation reuses recorded surrounding-agent trajectories and therefore cannot capture traffic responses to ego actions~\cite{dauner2024navsim}. Closed-loop benchmarks execute model decisions in simulation, yet primarily assess ego-level outcomes~\cite{caesar2021nuplan,gulino2023waymax,jia2024bench2drive,zhou2026hugsim}. Traffic-flow studies quantify efficiency, stability, and disturbance evolution~\cite{helbing2001traffic,talebpour2016traffic,liu2018mixedcacc,stern2018waves,chen2026waymotraffic}, but typically analyze observed trajectories or state-based controllers without incorporating the visual perception--planning loop of end-to-end systems. As a result, visual closed-loop evaluation and traffic-impact analysis remain insufficiently integrated, limiting systematic assessment of how end-to-end driving systems affect surrounding traffic.

Bridging this gap involves three connected challenges. First, evaluation needs a unified framework that links visual closed-loop execution to traffic-impact analysis, capturing policy actions, reactive background-vehicle responses, and resulting traffic measures in one traceable pipeline. Second, heterogeneous end-to-end systems require harmonization across execution and analysis: their camera inputs, state histories, trajectory formats, candidate-selection procedures, and control interfaces vary, while valid comparisons require consistent execution semantics and aligned vehicle identities, timestamps, and observation windows. The framework must accommodate each policy's native requirements while producing comparable records. Third, traffic impacts span local following responses, fleet dynamics, temporal disturbances, and persistent traffic burden. Quantifying these effects requires consistent response definitions and observation denominators that account for common vehicle--time support, unequal run durations, and distinct collision phases.

To address these challenges, \sflow{} links visual closed-loop execution to multiscale traffic-impact analysis through a matched, phase-aware evaluation framework. Built on a high-fidelity 3D Gaussian Splatting (3DGS) simulator~\cite{zhou2026hugsim}, it combines policy adapters, a common trajectory-to-control interface, and operationally validated reactive background traffic for controlled policy comparisons. The protocol matches background-vehicle identities and absolute-time windows, separates collision phases, and normalizes oscillation statistics by valid exposure, accounting for unequal rollout durations. Following responses, paired fleet dynamics, speed oscillations, and post-collision burden jointly characterize how ego actions affect surrounding traffic, from local interactions to persistent consequences.

The main contributions are summarized as follows:
\begin{itemize}
\item \sflow{} introduces a unified framework that couples photorealistic closed-loop execution, reactive traffic, and multiscale impact analysis, making surrounding-traffic responses an explicit outcome of end-to-end driving evaluation.
\item A matched, phase-aware protocol integrates vehicle--time matching, collision-phase separation, and exposure normalization with policy-specific adaptation, enabling comparable traffic-impact assessment across heterogeneous systems and unequal rollout durations.
\item Across 1,800 controlled rollouts, multiscale analyses of five end-to-end systems reveal consistent, measurable differences in surrounding-vehicle behavior relative to matched rule references, including increased kinematic fluctuations even without collisions, higher exposure-normalized oscillation candidate rates, and excess post-collision burden. These findings establish background-traffic impact as an important outcome of closed-loop evaluation.
\end{itemize}

\section{Related Work}
\label{sec:related}
\paragraph{Visual driving evaluation.}
\looseness=-1
Planning-oriented systems such as UniAD~\cite{hu2023uniad}, diffusion planners~\cite{liao2025diffusiondrive}, world--action models~\cite{wang2026wajepa}, and vision--language planners~\cite{lu2026onevl} motivate evaluation beyond individual prediction components. NAVSIM~\cite{dauner2024navsim} provides data-driven non-reactive evaluation, while Bench2Drive~\cite{jia2024bench2drive} evaluates closed-loop driving abilities. UniSim~\cite{yang2023unisim}, NeuroNCAP~\cite{ljungbergh2024neuroncap}, HUGSIM~\cite{zhou2026hugsim}, Bench2Drive-R~\cite{you2024bench2driver}, and DecoupleGS~\cite{li2026decouplegs} connect rendered observations to interactive execution. While prior simulators enable interactive visual driving, their benchmark protocols do not jointly emphasize matched surrounding-vehicle observations, collision-phase-aware comparison, and multiscale traffic-response measurements.

\begin{figure*}[t]
\centering
\includegraphics[width=.96\textwidth]{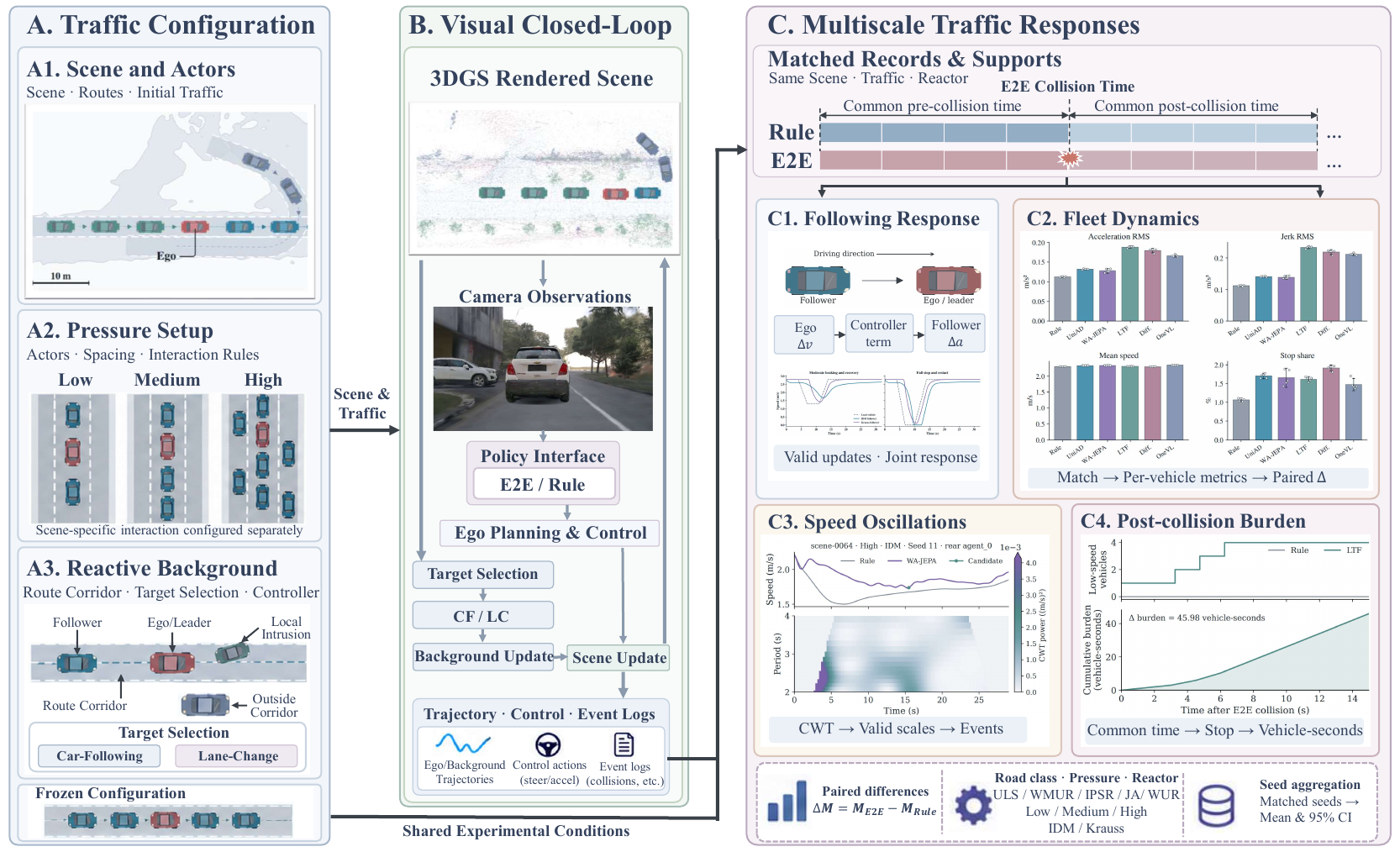}
\caption{\textbf{Scene2Flow overview.} Traffic configuration supplies scene, routes, pressure, and reactive actors. Visual closed-loop execution generates trajectory/control/event records. Matched observations support following, fleet, oscillation, and post-collision analyses.}
\label{fig:method}
\end{figure*}

\paragraph{Automated-vehicle impacts on traffic flow.}
\looseness=-1
Mixed-traffic models~\cite{talebpour2016traffic,liu2018mixedcacc}, controller comparisons~\cite{bhatia2020local}, and empirical trajectory analyses~\cite{chen2026waymotraffic} examine automated-vehicle impacts. Experiments demonstrate wave dissipation by one controlled vehicle~\cite{stern2018waves} and disturbance amplification in commercial ACC platoons~\cite{gunter2021acc}. We extend this perspective to matched visual end-to-end evaluation.

\paragraph{Traffic-impact assessment methods.}
\looseness=-1
Trajectory processing and common random numbers support controlled comparisons~\cite{thiemann2008trajectories,yang1991common}. Car-following and controller-response studies assess local reactions~\cite{bhatia2020local,gunter2021acc}; fleet studies track speed, braking, throughput, and stops~\cite{stern2018waves,bhatia2020local,daganzo2007gridlock}. Wavelet methods characterize oscillations and finite-record edge effects~\cite{zheng2011applications,zheng2012wavelet,torrence1998wavelet}, while incident studies quantify recovery and excess delay~\cite{hojati2014duration,habtemichael2015incident}. A unified protocol must connect these measures to matched, phase-aware visual closed-loop analysis.

\section{Methodology}
\label{sec:method}
To quantify the impact of end-to-end ego policies on surrounding traffic, \sflow{} combines traffic configuration, unified execution, and matched multiscale analysis in a 3DGS simulator (\cref{fig:method}). Each policy is executed from the same saved initial traffic.

\subsection{Traffic configuration and reactive background}
\label{sec:traffic}
We use the 3DGS-based HUGSIM~\cite{zhou2026hugsim,kerbl2023gaussian} to render PandaSet~\cite{xiao2021pandaset} and nuScenes~\cite{caesar2020nuscenes} scenes with background-car assets from 3DRealCar~\cite{du2025realcar}. Each scene has three frozen traffic-pressure configurations specifying actors, directed routes, footprints, initial states, target speeds, and interactions; the same configurations are reused across ego policies.

\paragraph{Corridor-based target selection.}
To select leaders amid adjacent, oncoming, and intruding traffic, each follower projects actors onto a finite route corridor. For length $L$, width $w$, and route-relative heading $\theta$, the corridor footprint is
\begin{equation}
\begin{aligned}
\rho_{\parallel}&=\tfrac12(L|\cos\theta|+w|\sin\theta|),\\
\rho_{\perp}&=\tfrac12(L|\sin\theta|+w|\cos\theta|),
\end{aligned}
\label{eq:corridor}
\end{equation}
where $b_j=1.8+\rho_{\perp,j}+0.3$\,m (half-width 1.8\,m, margin 0.3\,m). The ordinary leader is the nearest forward candidate inside the corridor whose route-relative heading is within $45^\circ$ and which satisfies $s_j>s_f$ and $\max\{|\ell_j|,d_j\}\leq b_j$. Its net gap and route-projected speed are $g_j=s_j-s_f-\rho_{\parallel,f}-\rho_{\parallel,j}$ and $v_l=v_j\cos\theta_j$; intrusion and conflict-yield checks remain separate.

\paragraph{Longitudinal reactions.}
The main matrix uses IDM~\cite{treiber2000congested} and
Krauss~\cite{krauss1997metastable} longitudinal reactors at a 0.25\,s step,
with a 2\,m minimum gap and 1\,s headway selected on the startup sweep of \cref{tab:credibility}.
IDM uses $(a_{\rm I},b_{\rm I})=(2,4)$\,m/s$^2$ and $\delta=4$; Krauss uses
$(a_{\rm K},b_{\rm K})=(1,4)$\,m/s$^2$ with $\sigma=0$; the IDM values and step follow
HUGSIM~\cite{zhou2026hugsim}, whereas the Krauss values are held fixed. Both record post-update
acceleration for response analysis. The lane-change supplement uses LimSim and
IDM+MOBIL~\cite{wen2023limsim,kesting2007mobil}. Remaining constants are listed with their values in
Suppl.~A.3. On recorded states, $\pm0.2$\,m corridor-width changes alter leader identity in
0.3--4.4\% of updates, and the positive acceleration and IDM jerk limits are reached in 0.7--2.1\% and 1.1--1.7\% of updates (Suppl.~D.4). Full reactor updates are given in Suppl.~C.1 and Algorithm~S1.

\begin{table*}[!t]
\captionsetup{position=top,skip=3pt}
\caption{\textbf{Startup parameter comparison.} Mean speed covers the first 10\,s. Strong braking is acceleration below $-3.5$\,m/s$^2$ at the first update; early near-stop is speed below 0.2\,m/s in the first 4\,s. Denominators are selected followers and all background vehicles, respectively.}
\label{tab:credibility}
\centering\small
\setlength{\tabcolsep}{5pt}
\renewcommand{\arraystretch}{1.10}
\begin{tabular*}{\textwidth}{@{\extracolsep{\fill}}cccccccc@{}}
\toprule
\multirow[c]{2}{*}{\shortstack[c]{Scene\\(BG count)}} & \multirow[c]{2}{*}{\shortstack[c]{Min. gap /\\headway}} & \multicolumn{2}{c}{Mean speed (m/s)} & \multicolumn{2}{c}{Strong braking} & \multicolumn{2}{c}{Early near-stop}\\
\cmidrule(lr){3-4}\cmidrule(lr){5-6}\cmidrule(lr){7-8}
  &   & \multicolumn{1}{c}{IDM} & \multicolumn{1}{c}{Krauss} & \multicolumn{1}{c}{IDM} & \multicolumn{1}{c}{Krauss} & \multicolumn{1}{c}{IDM} & \multicolumn{1}{c}{Krauss}\\
\midrule
WMUR-034 (9) & 4 m / 1.9 s & 1.136 & 1.469 & 7/7 & 7/7 & 7/9 & 0/9\\
WMUR-034 (9) & 2 m / 1.9 s & 1.468 & 1.888 & 2/7 & 0/7 & 7/9 & 0/9\\
WMUR-034 (9) & 2 m / 1.0 s & 1.923 & 2.187 & 0/7 & 0/7 & 0/9 & 0/9\\
\midrule
WUR-090 (11) & 4 m / 1.9 s & 1.656 & 2.005 & 6/8 & 6/8 & 6/11 & 0/11\\
WUR-090 (11) & 2 m / 1.9 s & 1.983 & 2.369 & 0/8 & 0/8 & 3/11 & 0/11\\
WUR-090 (11) & 2 m / 1.0 s & 2.443 & 2.726 & 0/8 & 0/8 & 0/11 & 0/11\\
\bottomrule
\end{tabular*}

\end{table*}

\subsection{Unified visual closed-loop execution}
\label{sec:loop}
\begin{figure}[t]
\centering
\includegraphics[width=\linewidth]{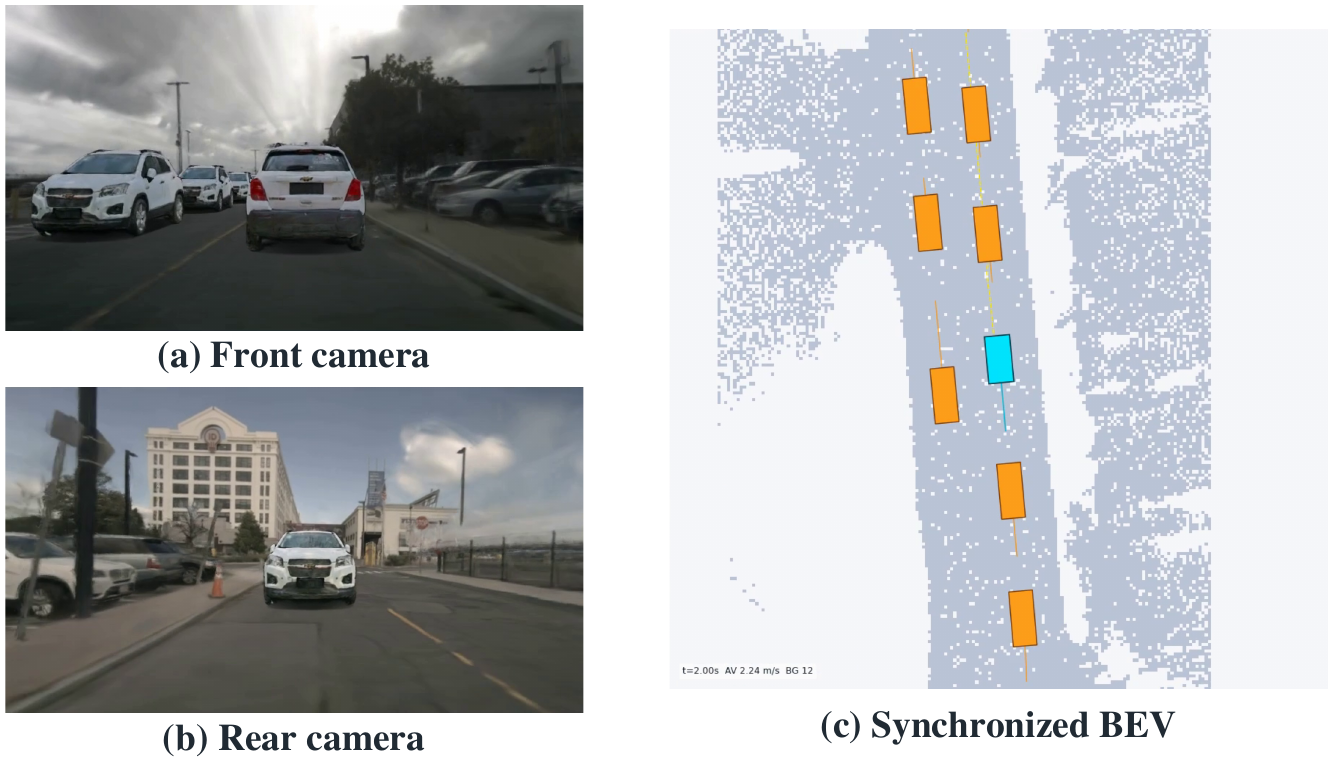}
\caption{\textbf{Synchronized camera views and BEV.} (a) Front and (b) rear cameras share the same frame as (c) BEV: scene 0064, \waj{}, IDM, high pressure, $t=2$\,s.}
\label{fig:live}
\end{figure}

From identical saved traffic states, each end-to-end policy and the rule reference execute separate
synchronous rollouts (\cref{fig:live}). Policy adapters supply model-specific sensor and history
inputs (\cref{tab:policy-interface}); the rule ego plans from vehicle states using IDM longitudinal
control and route tracking. A shared HUGSIM-derived converter (\texttt{traj2control})~\cite{zhou2026hugsim}
maps each planned trajectory and the current ego state to common acceleration and steering-rate
commands, which a tracker from HUGSIM follows. Background actors select targets and react through
IDM or Krauss before the next observation is rendered, and all trajectories, controls, and events
are logged for matched analysis. Although deployments share the simulation clock, control interface,
and initial traffic, sensors, history processing, candidate selection, and output normalization
remain model-specific; our comparisons therefore characterize the evaluated deployment
configurations rather than architecture-independent rankings.

\begin{table}[t]
\captionsetup{position=top,skip=2pt}
\caption{\textbf{Policy adapters.} Inputs and outputs used in the shared loop.}
\label{tab:policy-interface}
\centering\small
\setlength{\tabcolsep}{1.5pt}
\renewcommand{\arraystretch}{1.15}
\begin{tabular}{@{}>{\raggedright\arraybackslash}p{.19\linewidth}
               >{\raggedright\arraybackslash}p{.38\linewidth}
               >{\raggedright\arraybackslash}p{.38\linewidth}@{}}
\toprule
\multicolumn{1}{c}{Policy} & \multicolumn{1}{c}{Input adaptation} & \multicolumn{1}{c}{Output adaptation}\\
\midrule
Rule & Ego/neighbor state; route & Built-in $6\times2$\\
UniAD & Six RGB; state/history & Planning head: $6\times2$\\
\mbox{WA-JEPA} & Four RGB; 4-step history & $8\times2$ per 0.25\,s call\\
LTF & Three front RGB; state; zero-filled LiDAR & $8\times2$ plan\\
\shortstack[c]{Diffusion\\Drive} & Three RGB; state; actor points & One-candidate $8\times2$ plan\\
OneVL & Front RGB; ego/history & $8\times2$; forward-monotone norm.\\
\bottomrule
\end{tabular}
\end{table}

\subsection{Multiscale traffic-response analysis}
\label{sec:analysis}
To characterize how changes in ego behavior are associated with surrounding-vehicle responses, we progress from local interactions to fleet outcomes, temporal patterns, and post-collision consequences. Following responses use common pure-following updates; fleet metrics are evaluated on shared pre-collision support (the full run if collision-free); burden uses common post-collision vehicle-time; the continuous wavelet transform (CWT) uses phase-specific, scale-valid exposure.

\paragraph{Following response.}
For each common valid update, $A_k$ and $H_k$ indicate thresholded changes in ego speed and actual follower acceleration ($0.05$\,m/s and $0.05$\,m/s$^2$, respectively). $G_R$ marks a follower response aligned with the reactor-specific output change\textemdash{}IDM acceleration or Krauss safe speed. Thus, $E$ is the rate of ego-speed changes, while $J$ is the rate of such changes accompanied by an aligned follower response:
\begin{equation}
(E,J)=|\mathcal U|^{-1}\sum_{k\in\mathcal U}(A_k,A_kH_kG_R(k)).
\label{eq:following}
\end{equation}

\paragraph{Fleet dynamics.}
Smoothed finite differences of route progress yield speed, acceleration, and jerk. For each background vehicle, we compute mean speed, acceleration/jerk RMS, and low-speed/stop shares ($v<0.8$\,m/s and $v<0.2$\,m/s), then average the paired differences with equal weight per vehicle:
\begin{equation}
\Delta M_{p,c}=|\mathcal B_{p,c}|^{-1}\sum_{i\in\mathcal B_{p,c}}(m_{i,p,c}-m_{i,r,c}^{(p)}).
\label{eq:fleet}
\end{equation}

\paragraph{Speed oscillations.}
For each phase, we apply a Morlet CWT ($\omega_0=6$)~\cite{torrence1998wavelet} to the detrended speed. Per scene--pressure--reactor--role group, the candidate threshold is estimated from rule envelopes
alone as the larger of the 90th percentile and $\mathrm{med}+3\cdot1.4826\,\mathrm{MAD}$; local
maxima above it on the valid 2--4\,s support $\mathcal V_i$ count as candidates $N$, where
$P_i[k]$ is mean band power. Exposure, rate ($R$, candidates per 100 effective vehicle-minutes), and mean power are
\begin{equation}
\begin{aligned}
E_{\rm CWT}&=h\sum_i|\mathcal V_i|,\quad R=6000N/E_{\rm CWT},\\[-2pt]
\overline P&=hE_{\rm CWT}^{-1}\sum_i\sum_{k\in\mathcal V_i}P_i[k].
\end{aligned}
\label{eq:rate}
\end{equation}

\paragraph{Post-collision burden.}
For each matched vehicle--run record $i$, let $D_i$ be common post-collision duration and $\Delta q_i(\nu)$ the policy--rule low-speed/stop-share difference. The normalized excess burden is
\begin{equation}
\widetilde B_p(\nu)=60\frac{\sum_i\Delta q_i(\nu)D_i}{\sum_iD_i}.
\label{eq:burden}
\end{equation}
Thresholds $\nu$ are 0.8/0.2\,m/s; values are in excess vehicle-seconds per observed vehicle-minute. The lane-change supplement of \cref{sec:lanechange} uses its own fixed pair, 1.0/0.1\,m/s.

\paragraph{Aggregation and uncertainty.}
Fleet differences are averaged per seed, reported as five-seed means with 95\% $t$-intervals; pooled CWT statistics use seed-block bootstrap intervals instead, and other metrics use update or exposure denominators.

\section{Experiments}
\label{sec:experiments}

\begin{figure}[!t]
\centering
\includegraphics[width=\linewidth]{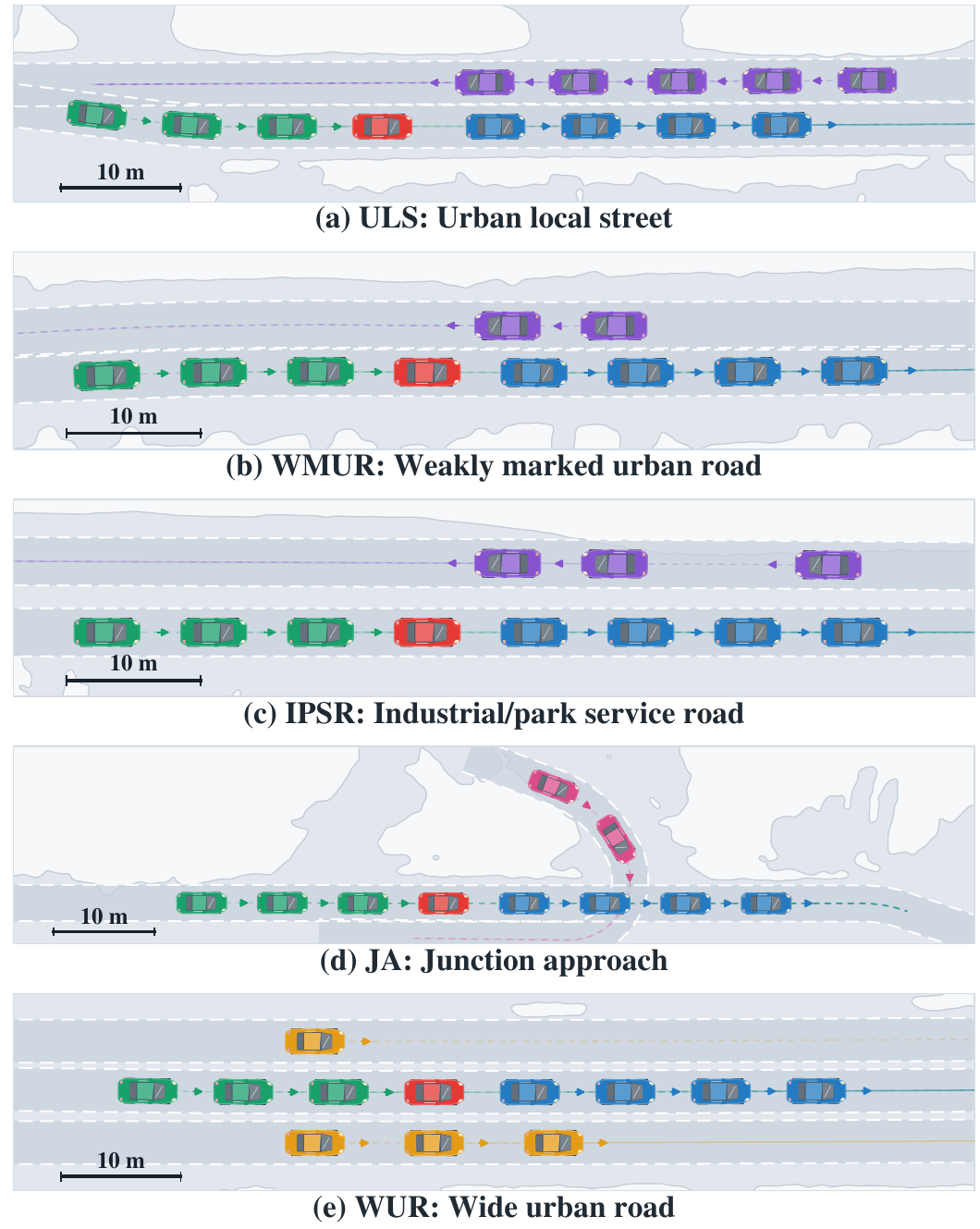}
\caption{\textbf{High-pressure traffic configurations.} Scenes (a)--(e) are scene-0064, PandaSet 034, scene-0528, scene-0051, and PandaSet 090, with 12/9/10/9/11 background vehicles.}
\label{fig:config}
\end{figure}

\subsection{Experimental setup}
\label{sec:setup}
We use two scenes in each of five road classes: urban local streets (ULS), weakly marked urban roads (WMUR), industrial/park service roads (IPSR), junction approaches (JA), and wide urban roads (WUR) (\cref{fig:config}). Three pressure levels specify scene-specific vehicle roles, spacing, and following, adjacent, or crossing interactions.

We test UniAD~\cite{hu2023uniad}, WA-JEPA~\cite{wang2026wajepa}, Latent TransFuser (LTF)~\cite{chitta2023transfuser}, DiffusionDrive~\cite{liao2025diffusiondrive}, and OneVL~\cite{lu2026onevl} against the rule reference. The matrix covers ten scenes, three pressures, two reactors, and five seeds:
\begin{equation}
N_{\rm runs}=10\!\times\!3\!\times\!2\!\times\!5\!\times\!(1+5)=1{,}800.
\label{eq:matrix}
\end{equation}
The matrix contains 300 rule and 1,500 policy runs; each policy run matches its rule reference at initialization (\cref{tab:outcomes}).

\begin{table}[!t]
\captionsetup{position=top,skip=3pt}
\caption{\textbf{Rollout outcomes.} E2E pools the five end-to-end policies. Other non-collision runs include 1,088 near-route-end and four terminations triggered by the map-boundary protection rule while the ego was still moving.}
\label{tab:outcomes}
\centering\small
\renewcommand{\arraystretch}{0.90}
\setlength{\tabcolsep}{5pt}
\begin{tabular*}{\linewidth}{@{\extracolsep{\fill}}lrrr@{}}
\toprule
\multicolumn{1}{c}{Outcome} & \multicolumn{1}{c}{Rule} & \multicolumn{1}{c}{E2E} & \multicolumn{1}{c}{Total}\\
\midrule
Collision & 0 & 703 & 703\\
Prolonged standstill & 5 & 0 & 5\\
Other non-collision & 295 & 797 & 1,092\\
\midrule
\multicolumn{1}{c}{Total} & 300 & 1,500 & 1,800\\
\bottomrule
\end{tabular*}

\end{table}

\subsection{Background-traffic credibility}
\label{sec:credibility}
\noindent\textbf{Configuration and startup.}
Static checks confirm route identity, finite-route geometry, and initial nonoverlap for the 90-configuration library and 60 final scene--pressure--reactor settings. We select two startup-sensitive high-pressure scenes and compare three settings for both reactors to remove first-step strong braking and early near-stops (\cref{tab:credibility}). The resulting minimum gap and headway are 2\,m and 1\,s.

\begin{figure}[!t]
\centering
\includegraphics[width=\linewidth]{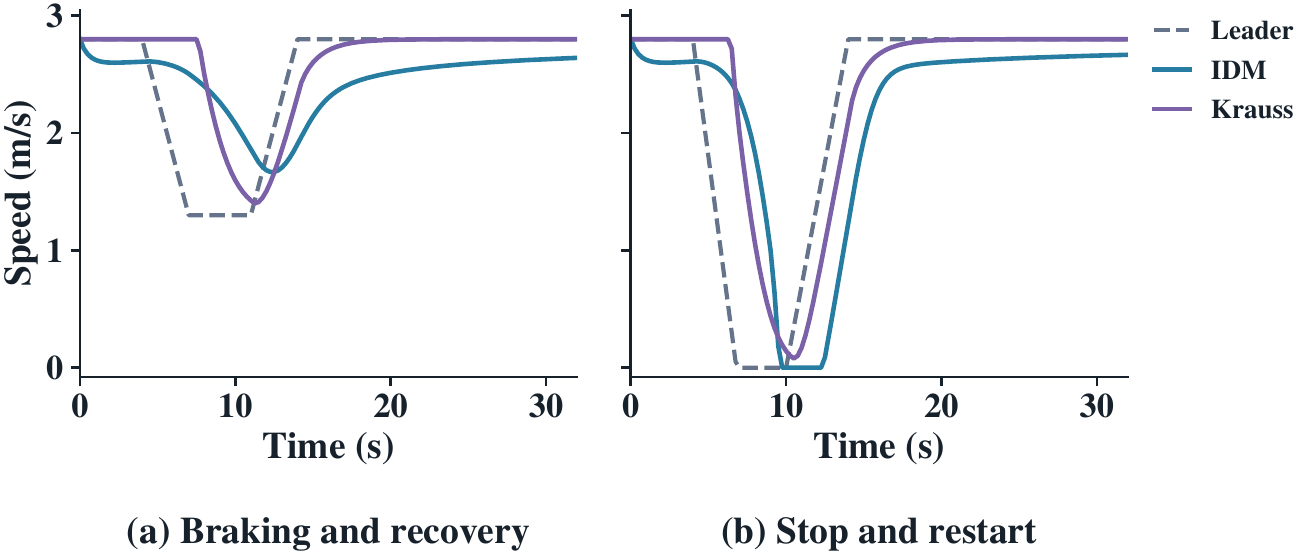}
\caption{\textbf{Controller response probes.} Identical leader inputs over 32\,s test braking and recovery for both reactors.}
\label{fig:probe}
\end{figure}

\paragraph{Controlled response.}
We test 32\,s leader-speed profiles that brake from 2.8 to 1.3\,m/s and recover, or stop fully and restart (\cref{fig:probe}a,b), plus separate queue probes. Both select the leader at every update and recover with positive gaps (minimum 2.03/2.08\,m); probes use $a_{\rm I}=1$ (formal runs: 2); both use a 1\,m/s$^2$ motion cap.

\begin{figure*}[!t]
\centering
\includegraphics[width=\textwidth,trim=70 0 0 0,clip]{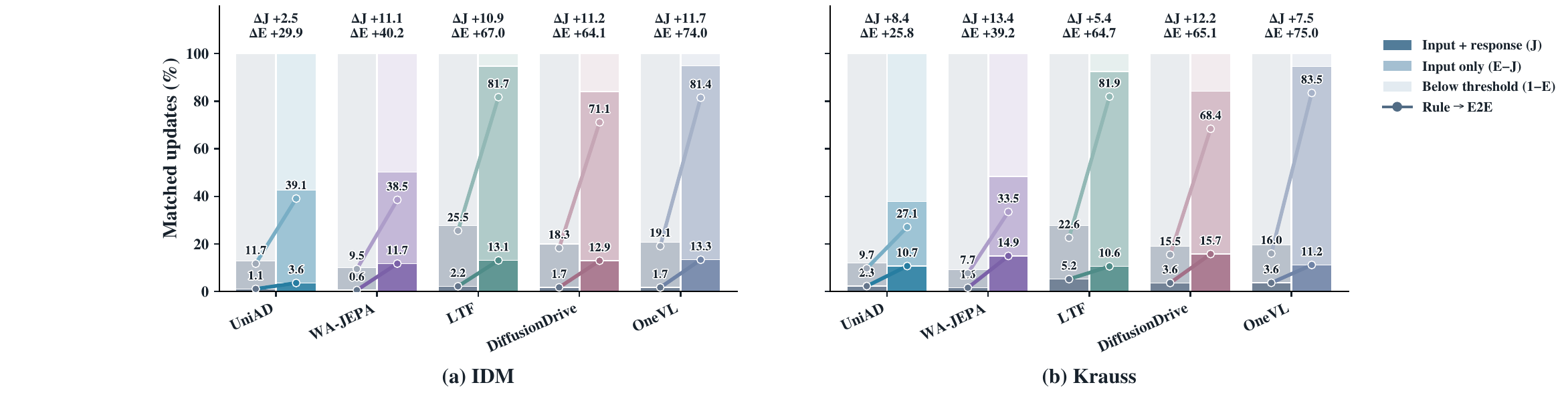}
\caption{\textbf{Following responses in matched control updates.} Each policy pairs rule (left) and tested-policy (right) columns. Shades partition common valid updates by input and response status. Lines connect the Rule and E2E rates for $J$ and $E{-}J$; point heights show each rate. $\Delta E$ and $\Delta J$ are differences in percentage points.}
\label{fig:following}
\end{figure*}

\begin{table*}[!t]
\captionsetup{position=top,skip=3pt}
\caption{\textbf{Overall background-fleet results:} Policy rows are paired differences over 300 conditions, reported as mean $\pm$ 95\% interval half-width across five seed means (60 conditions each). Low-speed/stop entries are \% for rule and percentage points for differences.}
\label{tab:fleet}
\centering\small
\setlength{\tabcolsep}{4pt}
\begin{tabular*}{\linewidth}{@{\extracolsep{\fill}}lrrrrr@{}}
\toprule
\multicolumn{1}{c}{Policy / reference} & \multicolumn{1}{c}{Accel. RMS (m/s$^2$)} & \multicolumn{1}{c}{Jerk RMS (m/s$^3$)} & \multicolumn{1}{c}{Mean speed (m/s)} & \multicolumn{1}{c}{Low-speed} & \multicolumn{1}{c}{Stop}\\
\midrule
Rule reference & 0.1128\,\textpm\,0.0018 & 0.1122\,\textpm\,0.0022 & 2.3065\,\textpm\,0.0012 & 1.41\,\textpm\,0.04 & 1.07\,\textpm\,0.05\\
\midrule
\multicolumn{6}{c}{\textit{E2E $-$ rule paired differences; last two columns in percentage points}}\\
UniAD & +0.0191\,\textpm\,0.0022 & +0.0292\,\textpm\,0.0035 & +0.0278\,\textpm\,0.0044 & +0.80\,\textpm\,0.13 & \underline{+0.64\,\textpm\,0.11}\\
WA-JEPA & +0.0152\,\textpm\,0.0047 & +0.0269\,\textpm\,0.0048 & \underline{+0.0312\,\textpm\,0.0066} & +0.91\,\textpm\,0.48 & +0.59\,\textpm\,0.28\\
LTF & \textbf{+0.0755\,\textpm\,0.0028} & \textbf{+0.1218\,\textpm\,0.0036} & +0.0063\,\textpm\,0.0029 & \textbf{+1.05\,\textpm\,0.11} & +0.55\,\textpm\,0.08\\
DiffusionDrive & \underline{+0.0666\,\textpm\,0.0041} & \underline{+0.1064\,\textpm\,0.0070} & -0.0059\,\textpm\,0.0055 & \underline{+1.04\,\textpm\,0.11} & \textbf{+0.85\,\textpm\,0.07}\\
OneVL & +0.0532\,\textpm\,0.0040 & +0.0998\,\textpm\,0.0043 & \textbf{+0.0414\,\textpm\,0.0030} & +0.45\,\textpm\,0.14 & +0.41\,\textpm\,0.14\\
\bottomrule
\end{tabular*}

\end{table*}

\paragraph{Closed-loop verification.}
We then audit all formal configurations using 300 rule-ego runs: in every configuration a rear
vehicle selects the ego as leader (150/150 per reactor), no eligible oncoming vehicle is mislabeled
(0/55), and first-step strong braking and sampled background overlap are absent (0/150 each). All
100 high/low pressure pairs reproduce the expected contrast (50/50 per reactor), so the matched
references rest on responsive, operationally compatible traffic.

\subsection{Following responses to ego behavior}
\label{sec:following}
We analyze logged ego speeds and actual follower accelerations using \cref{eq:following}, with change thresholds of 0.05\,m/s and 0.05\,m/s$^2$, respectively. Comparisons use common pure-following updates, where the same follower selects ego at the same time in both runs; unmatched updates are excluded. Relative to the rule reference, all five policies exhibit more frequent ego-speed changes (+25.80--+75.01 percentage points) and higher joint rates of ego-speed changes and aligned follower responses on common valid updates (+2.50--+11.66 for IDM; +5.38--+13.37 for Krauss, in percentage points; \cref{fig:following}). Although $J$ increases, the conditional alignment proportion $C=J/E$ decreases, indicating that the increase in joint events is primarily associated with more frequent ego-speed changes rather than a higher alignment probability per change. This pattern is also reflected in the increased $E{-}J$ share in \cref{fig:following}. These estimates are conditional on common valid updates: among updates where both arms select the ego as leader, 65--97\% enter this support, whereas the share of all background updates is 6.0--16.6\% because most vehicles never follow the ego. Leader identity also differs between the two arms in 1.3--6.0\% of matched updates (Suppl.~D.5). Independently varying ego-speed and follower-acceleration thresholds over 0.01/0.05/0.1\,m/s and 0.01/0.05/0.1\,m/s$^2$, respectively, gives positive joint-response contrasts in 88 of 90 policy--reactor--threshold cells.

\subsection{Fleet responses across road classes and pressures}
\label{sec:fleetresults}

\begin{figure*}[!t]
\centering
\includegraphics[width=0.95\textwidth]{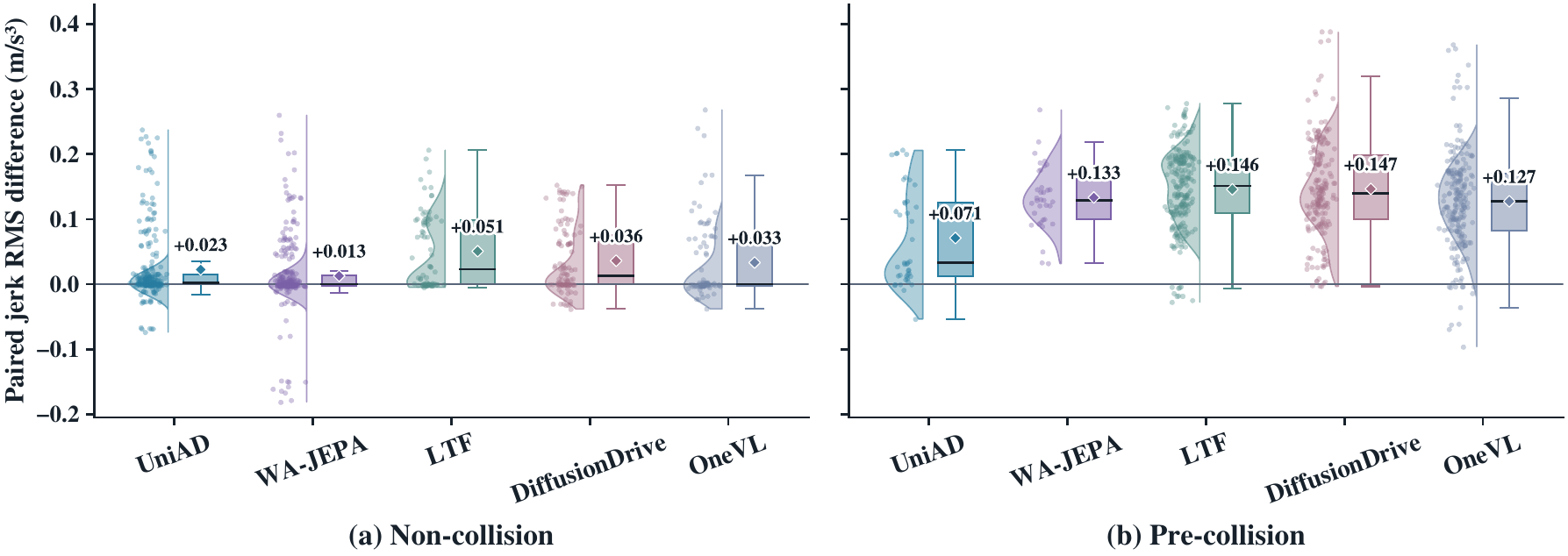}
\caption{\textbf{Time-phase check of the fleet response.} Paired background jerk-RMS differences over common observation windows. Dots denote matched runs, half violins density, boxes median/interquartile range, and diamonds means. Seed intervals appear in \cref{tab:fleet}.}
\label{fig:windows}
\end{figure*}

\noindent\textbf{Overall and temporal evidence.}
Applying the paired fleet calculation in \cref{eq:fleet}, all five policies increase background acceleration and jerk RMS relative to matched references, with five-seed 95\% intervals above zero (\cref{tab:fleet}); the increases recur in 47/50 and 46/50 scene--policy means. Jerk differences remain positive in non-collision execution (+0.0128--+0.0507\,m/s$^3$) and strictly pre-collision windows (+0.0710--+0.1465\,m/s$^3$; \cref{fig:windows}) and persist under 1/3/5/7-point smoothing. Pooled low-speed and stop fractions rise, while speed changes have both signs. All 200 leave-one-scene-out contrasts across jerk RMS, CWT candidate rate, and the two post-collision burden measures remain positive, and scene-block bootstrap intervals likewise exclude zero (Suppl.~D.5).

\begin{figure}[!t]
\centering
\includegraphics[width=.97\linewidth]{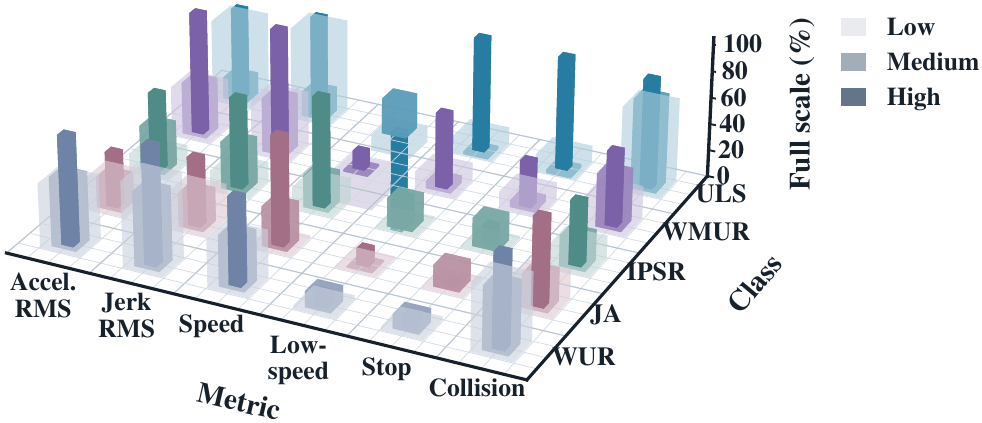}
\caption{\textbf{Road-class and pressure responses.} Heights show $100x_m/s_m$ (\%): $x_m$ is a paired difference for the first five metrics and collision frequency for the sixth. Nested bars denote low/medium/high pressures. Reference scales $s_m$, in axis order, are 0.10\,m/s$^2$, 0.15\,m/s$^3$, 0.10\,m/s, 5\,pp, 4\,pp, and 100\%.}
\label{fig:category}
\end{figure}

\paragraph{Road class and actual pressure.}
Each class--pressure cell averages 100 matched comparisons. All five road classes under high pressure exhibit positive jerk-RMS differences (+0.0766--+0.1392\,m/s$^3$) and increased low-speed occupancy (+0.49--+4.31\,pp), both
remaining positive within each temporal group (\cref{fig:category}). ULS combines lower speed with more stopping; IPSR/WUR combine higher mean speed with increased jerk and low-speed occupancy. Some medium-pressure ULS/JA and reactor-specific cells reverse sign. Across road classes, the overall pattern is one of increased background kinematic fluctuation, with recurrent low-speed and stopping changes whose direction and magnitude depend jointly on road layout, pressure configuration, policy, and reactor.

\subsection{Speed oscillations and persistent burden}
\label{sec:oscillation}

\begin{figure}[!t]
\centering
\includegraphics[width=.97\linewidth]{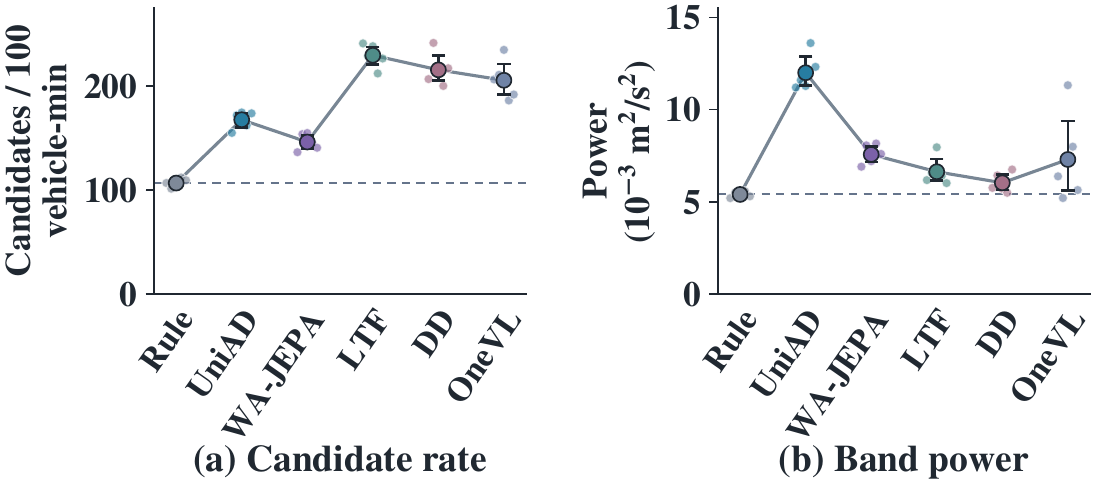}
\caption{\textbf{Background speed oscillations.} Exposure-normalized oscillation-candidate rates and mean band power across policies, pooled over separately transformed non-collision, pre-collision, and post-collision phases. Dashed lines indicate rule-reference values.}
\label{fig:cwt}
\end{figure}

\paragraph{Oscillations.}
Using the phase-wise CWT in \cref{eq:rate}, we count eligible local speed-oscillation candidates identified by the shared wavelet-power threshold and speed-range/spacing checks. Pooling counts and valid exposure after separately transformed non-collision, pre-collision, and post-collision phases yields rates of 146.24--229.78 per 100 effective vehicle-minutes, versus 106.72 for rule. Pooled 2--4\,s band-power estimates are also higher for all policies (\cref{fig:cwt}); same-seed paired rate differences are positive (+22.98--+148.87). The 2--4\,s rate contrasts remain positive across nine reference-threshold settings for every policy. Within the main experimental matrix, the evaluated policies exhibit higher detected speed-oscillation candidate rates per unit of valid exposure than the rule reference; unlike the fleet metrics, these rates use each run's own phase-valid exposure rather than a shared vehicle--time window (Suppl.~C.2). On common vehicle--time and valid-scale support, all five contrasts remain positive and every policy also yields more raw candidates than the rule reference, although magnitudes shift by up to 64\% and pre-collision support is sparse for several policies; all seed- and scene-block bootstrap intervals on this support exclude zero (Suppl.~D.6).

\paragraph{Subsequent burden.}

Of the 703 collision runs, 700 have common post-collision support; the three excluded WA-JEPA runs have rule references that end at 20\,s, before their collisions at 22.8--30\,s. Every policy group accumulates excess low-speed and stop time (\cref{tab:burden}): 19.03--21.94 and 17.54--20.36 vehicle-seconds per observed vehicle-minute, respectively. These entries draw only on runs where the tested policy collides; they describe the burden observed in those runs. Recomputing on the same pairs at near-stop thresholds of 0.5/0.8/1.0 and standstill thresholds of 0.1/0.2/0.3\,m/s keeps every policy positive, with a maximum change of 0.60 vehicle-seconds per vehicle-minute (Suppl.~D.4).

\begin{table}[!t]
\captionsetup{position=top,skip=3pt}
\caption{\textbf{Post-collision excess burden.} $n$ is the number of accident runs with common post-collision support; exposure sums common background-vehicle time. Values describe accident trajectories minus their rule counterparts.}
\label{tab:burden}
\centering\small
\renewcommand{\arraystretch}{0.94}
\setlength{\tabcolsep}{3pt}
\begin{tabular*}{\linewidth}{@{\extracolsep{\fill}}lrrrr@{}}
\toprule
\multicolumn{1}{c}{\multirow{2}{*}{Policy}} & \multicolumn{1}{c}{\multirow{2}{*}{$n$}} & \multicolumn{1}{c}{Exposure} & \multicolumn{1}{c}{$B_{\rm low}$} & \multicolumn{1}{c}{$B_{\rm stop}$}\\
 & & \multicolumn{1}{c}{(veh-min)} & \multicolumn{2}{c}{(veh-s / veh-min)}\\
\midrule
UniAD & 41 & 59.23 & \underline{20.98} & \underline{20.30}\\
WA-JEPA & 32 & 61.93 & \underline{20.98} & 19.48\\
LTF & 224 & 337.48 & 19.03 & 17.54\\
DiffusionDrive & 191 & 274.47 & 20.84 & 19.39\\
OneVL & 212 & 308.67 & \textbf{21.94} & \textbf{20.36}\\
\bottomrule
\end{tabular*}

\end{table}

\subsection{Controlled lane-change supplement}
\label{sec:lanechange}
In a separate two-scene, seven-vehicle platoon experiment, the nearest leader BG3 and follower BG5
are allowed to change lanes individually or jointly under LimSim and IDM+MOBIL (Suppl.~F). Targeted changes occur in all front and joint conditions and in 58/60 (LimSim) versus 60/60 (IDM+MOBIL) rear cases. Under the rear-change condition, UniAD reduces BG5's mean speed by 0.934/1.232\,m/s and increases its IDM+MOBIL low-speed share by 16.8 percentage points (95\% interval: 15.7--18.0). Fleet-level speed differences span $-0.029$ to $+0.006$\,m/s and jerk differences $-0.018$ to $+0.084$\,m/s$^3$, varying by policy and reactor (\cref{tab:lanechange_compact}).

\begin{table}[!t]
\captionsetup{position=top,skip=2pt}
\caption{\textbf{Paired lane-change differences.} Policy--rule contrasts for the two fleet metrics that separate policies; values are LimSim / IDM+MOBIL.}
\label{tab:lanechange_compact}
\centering\small
\setlength{\tabcolsep}{3pt}
\begin{tabular*}{\linewidth}{@{\extracolsep{\fill}}lrr@{}}
\toprule
\multicolumn{1}{c}{Policy} & \multicolumn{1}{c}{$\Delta$ speed (m/s)} & \multicolumn{1}{c}{$\Delta$ jerk RMS (m/s$^3$)}\\
\midrule
UniAD & $-0.028$ / $-0.029$ & $+0.024$ / $+0.072$\\
WA-JEPA & $+0.005$ / $+0.002$ & $-0.004$ / $+0.000$\\
LTF & $+0.006$ / $+0.004$ & $-0.018$ / $+0.003$\\
DiffusionDrive & $-0.024$ / $-0.021$ & $+0.049$ / $+0.066$\\
OneVL & $-0.021$ / $-0.005$ & $+0.037$ / $+0.084$\\
\bottomrule
\end{tabular*}
\end{table}

\subsection{Ablation studies}
\label{sec:ablations}
We ablate corridor-based target selection, leader-speed input isolation, collision-phase segmentation,
and CWT exposure normalization (\cref{tab:ablations}). With identical trajectories, corridor ON/OFF
yields 5/5 versus 0/5 intrusion responses; OFF first overlaps at 6.75\,s. At fixed common updates and
the main input/response thresholds, replacing full-output alignment with isolated leader-speed
contributions changes aligned-event counts in both reactors, separating this input from concurrent
follower-speed and gap changes. With matched actors/times fixed, including post-collision observations
reverses the pooled speed difference (+0.0202 to $-0.1750$\,m/s) and amplifies low-speed/stop
differences. Four of the five policies produce fewer raw oscillation candidates than the rule
reference, whereas all five have higher exposure-normalized rates.

\begin{table}[!t]
\captionsetup{position=top,skip=3pt}
\caption{\textbf{Mechanism and analysis ablations.} Controller entries count aligned updates (E2E/rule); Split/Whole exclude/include post-collision time. CWT contrasts use raw counts or candidates per 100 effective vehicle-minutes.}
\label{tab:ablations}
\centering\small
\renewcommand{\arraystretch}{0.94}
\setlength{\tabcolsep}{4pt}
\begin{tabular*}{\linewidth}{@{\extracolsep{\fill}}lrr@{}}
\toprule
\multicolumn{3}{c}{\textbf{Background credibility}}\\
\multicolumn{1}{c}{\textit{Corridor}} & \multicolumn{1}{c}{\textit{ON}} & \multicolumn{1}{c}{\textit{OFF}}\\
Intrusion response (runs) & 5/5 & 0/5\\
First overlap (s) & None & 6.75\\
\midrule
\multicolumn{3}{c}{\textbf{Post-analysis validation}}\\
\multicolumn{1}{c}{\textit{Aligned events}} & \multicolumn{1}{c}{\textit{Full}} & \multicolumn{1}{c}{\textit{Isolated}}\\
IDM (E2E / rule) & 3,597 / 1,541 & 2,130 / 170\\
Krauss (E2E / rule) & 4,106 / 1,231 & 3,927 / 841\\
\cmidrule[0.3pt](lr){1-3}
\multicolumn{1}{c}{\textit{Fleet difference}} & \multicolumn{1}{c}{\textit{Split}} & \multicolumn{1}{c}{\textit{Whole}}\\
Speed (m/s) & +0.0202 & $-$0.1750\\
Low-speed (pp) & +0.85 & +9.72\\
Stop (pp) & +0.61 & +8.93\\
\cmidrule[0.3pt](lr){1-3}
\multicolumn{1}{c}{\textit{CWT difference (LTF)}} & \multicolumn{1}{c}{\textit{Count}} & \multicolumn{1}{c}{\textit{Rate}}\\
E2E $-$ rule & $-$47 & +123.07\\
\bottomrule
\end{tabular*}

\end{table}

\begin{samepage}
  \section{Conclusion}
\looseness=-1
\sflow{} enables quantitative traffic-impact evaluation through operationally validated reactive background traffic, unified visual execution, and matched multiscale analysis. Within the evaluated scenes and reactive-traffic configurations, replacing the rule-based ego controller with the tested end-to-end policies produces measurable changes in background-vehicle behavior, including local following responses, fleet kinematics, and phase-specific oscillation statistics. Future work will extend traffic-impact evaluation from individual scenes to connected road networks and enable bidirectional coupling with a two-dimensional traffic simulator.

\par
\end{samepage}
\linespread{1}\selectfont

{\small
\setlength{\bibsep}{0.35pt plus 0.2pt}
\setlength{\baselineskip}{9.2pt}

}

\twocolumn[{\centering
  {\Large\bfseries Scene2Flow: Supplementary Material\par}%
  \vspace{16pt}%
}]
\pdfbookmark[0]{Supplementary Material}{supplementary-material}
\appendix
\setcounter{algorithm}{0}
\renewcommand{\thealgorithm}{S\arabic{algorithm}}
\renewcommand{\theHalgorithm}{supp.\arabic{algorithm}}
\setcounter{equation}{0}
\renewcommand{\theequation}{S\arabic{equation}}
\setcounter{figure}{0}
\renewcommand{\thefigure}{S\arabic{figure}}
\renewcommand{\theHfigure}{supp.\arabic{figure}}
\setcounter{table}{0}
\renewcommand{\thetable}{S\arabic{table}}
\renewcommand{\theHtable}{supp.\arabic{table}}
\renewcommand{\theHequation}{supp.\arabic{equation}}
\noindent This supplement follows the main paper's section order and expands the material needed to reproduce and interpret its claims. Appendix A corresponds to main-paper Secs.~3.1, 3.2, and 4.1 and records the frozen scenes, policy interfaces, and reactor parameters. Appendix B expands Sec.~4.2 with the corridor, startup, controlled-response, and full-configuration checks. Appendix C gives the calculations used in Sec.~3.3, while Appendix D reports the threshold and numerical-stability checks supporting Secs.~4.3--4.5. Appendix E expands the class, pressure, reactor, and temporal results in Secs.~4.4--4.5. Appendix F documents the additional lane-change matrix introduced in Sec.~4.6; Appendix G gives the detailed outcomes of the four ablations in Sec.~4.7. Appendix H analyzes a synchronized case from the junction/high-pressure matrix in Secs.~4.1 and 4.4, and Appendix I describes the numerical archive and reproduction order. In marked tables, bold and underlining indicate the largest and second-largest distinct policy estimates, excluding rule; ties share rank. Tables and figures provide the summarized evidence; manifests and analysis files preserve full-precision states, configurations, seeds, and derived records.

\section{Reproducible traffic and deployment settings}
\label{app:configs}
\subsection{Scenes and pressure configurations}
The ten scenes provide two representatives per road class. Each has three saved layouts, reused across both reactors and all six ego policies. \Cref{app:tab:layouts} lists all 30 scene--pressure layouts and their dataset sources, role counts, and desired-speed ranges. The ten selected scenes use PandaSet and nuScenes. PS and SC abbreviate PandaSet IDs and the \texttt{scene-} prefix. Counts are actual saved actors: final high-pressure PS-034/090 layouts have nine/eleven vehicles. Exact positions, headings, role speeds, route polylines, and all seed-specific states are retained as data files. Pressure changes saved actor populations, spacing, and scene-level interactions while the formal reactor parameters remain fixed. Seed-specific initial states are loaded from each saved run configuration, keeping the same physical state and directed routes within every policy--rule pair.

\begin{table*}[t]
\captionsetup{position=top,skip=3pt}
\caption{\textbf{Final scene--pressure layouts.} All 30 layouts are shared by both reactors. Role counts follow front/rear/adjacent/opposing/crossing; L/M/H denote pressure. Desired-speed ranges span all three pressures; per-pressure values and initial states are retained in the numerical archive.}
\label{app:tab:layouts}
\centering\small
\setlength{\tabcolsep}{2pt}
\begin{tabular*}{\textwidth}{@{\extracolsep{\fill}}cccccccc@{}}
\toprule
Class & Scene & Dataset & BG L/M/H & Low roles & Medium roles & High roles & $v_0$ (m/s)\\
\midrule
\multicolumn{1}{c}{\multirow[c]{2}{*}{ULS}} & SC-0064 & nuScenes & 5/8/12 & 2/2/0/1/0 & 3/2/0/3/0 & 4/3/0/5/0 & 2.0--3.0\\
 & SC-0411 & nuScenes & 3/8/11 & 2/1/0/0/0 & 3/2/0/3/0 & 4/3/0/4/0 & 2.0--3.0\\
\multicolumn{1}{c}{\multirow[c]{2}{*}{WMUR}} & PS-033 & PandaSet & 3/5/7 & 2/1/0/0/0 & 3/2/0/0/0 & 4/3/0/0/0 & 2.0--2.8\\
 & PS-034 & PandaSet & 4/8/9 & 2/1/0/1/0 & 3/2/0/3/0 & 4/3/0/2/0 & 2.0--3.0\\
\multicolumn{1}{c}{\multirow[c]{2}{*}{IPSR}} & SC-0062 & nuScenes & 3/5/7 & 2/1/0/0/0 & 3/2/0/0/0 & 4/3/0/0/0 & 2.0--2.8\\
 & SC-0528 & nuScenes & 4/8/10 & 2/1/0/1/0 & 3/2/0/3/0 & 4/3/0/3/0 & 2.0--3.0\\
\multicolumn{1}{c}{\multirow[c]{2}{*}{JA}} & PS-019 & PandaSet & 4/7/10 & 2/1/1/0/0 & 3/2/2/0/0 & 4/3/3/0/0 & 2.0--2.8\\
 & SC-0051 & nuScenes & 4/6/9 & 2/2/0/0/0 & 3/2/0/0/1 & 4/3/0/0/2 & 1.5--2.8\\
\multicolumn{1}{c}{\multirow[c]{2}{*}{WUR}} & PS-090 & PandaSet & 5/9/11 & 2/1/2/0/0 & 3/2/4/0/0 & 4/3/4/0/0 & 2.6--3.4\\
 & PS-095 & PandaSet & 4/7/10 & 2/1/1/0/0 & 3/2/2/0/0 & 4/3/3/0/0 & 2.6--3.4\\
\bottomrule\end{tabular*}

\end{table*}

SC-0051 pressure also changes conflict structure: no crossing actor at low pressure, one yielding actor at medium, and two actors without explicit conflict-yield rules at high pressure. Reactor and intrusion responses remain active. The second JA scene, PS-019, uses its own following/adjacent layout. Thus pressure is interpreted through each scene's actual configuration, rather than a universal density label.

\subsection{Policy interfaces}
\label{app:interfaces}
All deployments return local trajectories to the common execution interface at a 0.25\,s simulation step. Shared task-conditioned waypoint correction is disabled. Sensor/history processing remains deployment-specific; \cref{app:tab:interfaces} records the interfaces actually evaluated. Four-hertz simulator requests and model history sampling are distinct: WA-JEPA assembles four 2\,Hz history steps while returning a plan at each 0.25\,s request. All local plans pass through the same trajectory-to-control function. Adapter camera selection, point construction, candidate selection, and disabled extra constraints are recorded for the deployed configurations.

\begin{table*}[t]
\captionsetup{position=top,skip=3pt}
\caption{\textbf{Policy interfaces.} Plan shapes are representative recorded outputs.}
\label{app:tab:interfaces}
\centering\small
\setlength{\tabcolsep}{4pt}
\begin{tabular*}{\textwidth}{@{\extracolsep{\fill}}lm{.29\textwidth}m{.52\textwidth}@{}}
\toprule
\multicolumn{1}{c}{Policy} & \multicolumn{1}{c}{Inputs} & \multicolumn{1}{c}{Recorded interface}\\
\midrule
Rule & Ego/neighbor states, route & Built-in longitudinal planner; oncoming speed cap; $6\times2$ plan\\
UniAD & Six RGB views, state/history & Planning-head output; $6\times2$ plan\\
WA-JEPA & Four RGB views, four-step history & 2 Hz temporal history; 0.25 s calls; $8\times2$ plan\\
LTF & Three front RGB views, ego state & Learned latent BEV; zero-LiDAR placeholder; straight command; $8\times2$ plan\\
DiffusionDrive & Three RGB views, state, scene/actor-surface points & One candidate; extra adapter safety layer disabled; $8\times2$ plan\\
OneVL & Front RGB, ego/history state & Extra route/BG/dynamic constraints off; forward normalization retained; $8\times2$ plan\\
\bottomrule
\end{tabular*}

\end{table*}

\paragraph{Archived interface checks.}
An audit of all 1,800 rollouts and 155,802 protocol records finds identical camera calibration and kinematic configuration within each of the 300 matched groups. All 113,622 ordinary/pre-collision plans are finite and unchanged by the shared runner; request timestamps advance by 0.25\,s without gaps. The runner blocks for each policy response before advancing simulation. Thus wall-clock inference duration is not injected as a policy-specific simulated delay. Plan waypoints use 0.5\,s spacing, distinct from the 0.25\,s replanning step; camera subsets and histories remain deployment-specific.

All 300 archived LTF logs record \texttt{latent=True}; the backbone replaces its LiDAR features with a learned latent, so zero-filled LiDAR is an interface placeholder. DiffusionDrive's 300 debug records contain 12,456 model calls: 12,355 use scene points plus actor-box surface samples; the remainder have no additional valid actor samples. Every call uses one candidate with the added safety layer and its fallback disabled. These inputs are simulator-constructed points. The rule reference supplies a transparent, operationally validated controller with IDM-style planning and route tracking.

\paragraph{OneVL forward normalization.}
The native-mode launcher disables added route/background/dynamic constraints, sets smoothing passes to zero, and relaxes the lateral-step cap. The conversion function still makes forward coordinates nondecreasing and clips them below at 0.5\,m. Among 11,378 ordinary/pre-collision returned plans, 1,565 contain at least one waypoint at this floor (4,399 waypoints in total). This audit records returned plans after that conversion; pre-conversion model outputs were not archived. The zero shared-runner intervention count above therefore describes the common execution stage, while this fixed adapter normalization is documented separately.

\subsection{Reactor and motion parameters}
\label{app:parameters}
\Cref{app:tab:parameters} separates control-law parameters from motion constraints. Desired speeds/caps follow vehicle roles; the full YAML archive records their exact values. The tuned controlled probes explicitly set IDM $a_{\rm I}=1$\,m/s$^2$, while formal runs use $a_{\rm I}=2$; both apply a positive motion cap of 1\,m/s$^2$. The rule ego has its own longitudinal settings, including representative headway 1.5\,s and standstill gap 3\,m. It generates local plans from ego and neighboring-box states, estimates leader speed across updates, tracks the configured path, and applies an oncoming speed cap.

\begin{table*}[t]
\captionsetup{position=top,skip=3pt}
\caption{\textbf{Formal background parameters.} Actual logged acceleration is measured after the state update; Krauss braking is governed by its safe-speed ceiling.}
\label{app:tab:parameters}
\centering\small
\setlength{\tabcolsep}{4pt}
\begin{tabular*}{\textwidth}{@{\extracolsep{\fill}}lll@{}}
\toprule
\multicolumn{1}{c}{Quantity} & \multicolumn{1}{c}{IDM} & \multicolumn{1}{c}{Krauss}\\
\midrule
Gap / time parameter & $s_0=2$ m / $T=1$ s & $g_{\min}=2$ m / $\tau=1$ s\\
Raw acceleration / braking coefficient & 2 / 4 m/s$^2$ & 1 / 4 m/s$^2$\\
Free-flow exponent / step & $\delta=4$ / 0.25 s & No exponent / 0.25 s\\
Positive motion update & 1 m/s$^2$ cap & Reachable speed $v_f+h$\\
Normal / emergency decel limit & 4 / 6 m/s$^2$ & Safe-speed ceiling\\
Jerk / noise & 1.8 m/s$^3$ jerk bound & $\sigma=0$; no IDM jerk bound\\
Corridor half-width / margin & 1.8 / 0.3 m & 1.8 / 0.3 m\\
\bottomrule
\end{tabular*}

\end{table*}

\paragraph{Parameter provenance.}
We distinguish four kinds of provenance, because not every constant has a literature source.
\emph{(i) Cited:} the IDM and Krauss functional forms and the dimensionless exponent $\delta=4$ follow the original formulations~\cite{treiber2000congested,krauss1997metastable}; the Morlet center frequency $\omega_0=6$ follows Torrence and Compo~\cite{torrence1998wavelet}; and the 0.25\,s step is HUGSIM's configured value~\cite{zhou2026hugsim}. \emph{(ii) Calibrated:} the 2\,m minimum gap and 1\,s headway are selected on the startup sweep of main-paper Table~1, which removes first-step strong braking and early near-stops, and the wavelet candidate threshold is estimated from rule-envelope statistics as $\max\{Q_{0.90},\operatorname{med}+3\cdot1.4826\operatorname{MAD}\}$. \emph{(iii) Swept:} the ego-speed and follower-acceleration thresholds, the CWT period band, the smoothing width, and the wavelet quantile and MAD multiplier are each varied over neighboring settings (Suppl.~D). \emph{(iv) Fixed a priori:} the remaining constants are engineering choices rather than measured values, and we do not attribute them to a standard or to driver calibration. These include the IDM and Krauss gains (2/4 and 1/4\,m/s$^2$), which are HUGSIM's defaults; the 1.8\,m/s$^3$ jerk limit; the 1\,m/s$^2$ positive cap; the 4/6\,m/s$^2$ normal and emergency deceleration; the 1.8\,m corridor half-width, the 0.3\,m margin, and the $45^\circ$ heading gate; the rule-reference headway and standstill gap (1.5\,s and 3\,m) and its 8\,m oncoming buffer with 2\,m/s$^2$ braking; the near-stop and standstill pairs (0.8/0.2\,m/s in the main matrix, 1.0/0.1\,m/s in the lane-change supplement); the candidate speed-range and spacing criteria (0.05\,m/s within $\pm1.5$\,s, at least 1\,s apart); the five seeds (11, 23, 37, 53, and 71, with initial-speed perturbations shared across paired runs); and the 32\,s probe duration. We list them so that the analysis is reproducible; where a constant was swept, the corresponding sensitivity is reported in Suppl.~D.

These settings fix the initial comparison conditions. The next section verifies that their geometry, startup, response, and pressure behavior operate as intended.

\section{Background-traffic credibility}
\label{app:credibility}
The checks proceed from target geometry to startup compatibility, reactor response, and full-configuration operation. This establishes the traffic conditions used in the policy-replacement experiment.

\subsection{Route-aware geometry}
\label{app:geometry}
A route is a finite directed polyline in horizontal coordinates $(x,z)$. Each vehicle is projected onto its closest clamped segment. Segment lengths accumulate to station $s$, the segment tangent gives heading $\phi$, and projection residual gives signed lateral offset $\ell$ and Euclidean distance $d$. For a body of width $w$, length $L$, and yaw $\psi$, projected support radii are
\begin{equation}
\begin{aligned}
\rho_{\parallel}&=\tfrac12 L|\cos(\psi-\phi)|+\tfrac12w|\sin(\psi-\phi)|,\\
\rho_{\perp}&=\tfrac12 L|\sin(\psi-\phi)|+\tfrac12w|\cos(\psi-\phi)|.
\end{aligned}
\end{equation}
For candidate $j$ relative to follower $f$, let $\Delta s=s_j-s_f$ and $b_j=1.8+\rho_{\perp,j}+0.3$\,m. The corridor test requires both $|\ell_j|\leq b_j$ and $d_j\leq b_j$. The second test bounds the actual finite geometry, including route ends. An ordinary leader also requires $\Delta s>0$ and $\cos(\psi_j-\phi_j)\geq0.70710678$. Its net gap is
\begin{equation}
g_j=\Delta s-\rho_{\parallel,f}-\rho_{\parallel,j}.
\end{equation}
Among eligible candidates, the nearest gap determines the leader. For a differently oriented vehicle, local intrusion requires corridor overlap and
\begin{equation}
\begin{aligned}
\Delta s+\rho_{\parallel,j}&\geq-\rho_{\parallel,f}-1,\\
\Delta s-\rho_{\parallel,j}&\leq \rho_{\parallel,f}+1.
\end{aligned}
\end{equation}
These bounds localize the response to the follower's longitudinal footprint plus 1\,m. Route-projected leader speed is $v_j\cos(\psi_j-\phi_j)$. A negative projected gap during intrusion describes overlap of longitudinal projections; two-dimensional oriented-body overlap is checked separately.

\Cref{app:alg:background} connects the target geometry to the two reactor updates. Leader and intrusion flags remain separate in the saved diagnostics.

\begin{algorithm}[t]
\caption{Route-aware background update}
\label{app:alg:background}
\small
\noindent\textbf{Input:} state $S_k$, directed routes, footprints, reactor $R$, motion/yield settings, step $h$.\par
\noindent\textbf{Output:} updated background states and target/control diagnostics.\par\smallskip
\begin{sflowcode}
\sline{\textbf{for each} active background follower $f$ \textbf{do}}
\sline[1]{Project $f$ and neighbors onto $f$'s finite route.}
\sline[1]{Compute station, lateral offset, tangent, and footprint support radii.}
\sline[1]{Build same-direction leader mask $L_f$ and local-intrusion mask $I_f$ (\cref{app:geometry}).}
\sline[1]{Set reaction candidates $Q_f\gets L_f\cup I_f$.}
\sline[1]{\textbf{if} $Q_f\neq\varnothing$ \textbf{then}}
\sline[2]{Select $j^*\gets\arg\min_{j\in Q_f}g_j$; read its gap and route-projected speed.}
\sline[1]{\textbf{else} use the no-leader branch.}
\sline[1]{\textbf{if} $R=\mathrm{IDM}$ \textbf{then}}
\sline[2]{Evaluate IDM; apply footprint/cut-in braking, acceleration bounds, and applicable jerk limit (\cref{app:eq:idm,app:eq:idm_update}).}
\sline[1]{\textbf{else} evaluate Krauss safe/reachable speed (\cref{app:eq:krauss}).}
\sline[1]{Advance along the route; apply configured route-end and scene-level yield/collision handling.}
\sline[1]{Record the resulting state, actual speed-derived acceleration, target, and interaction flags.}
\sline{\textbf{end for}}
\sline{\textbf{return} background states and diagnostics.}
\end{sflowcode}
\end{algorithm}

\subsection{Startup and controlled response}
Static checks cover the 90-configuration library and the 60 final scene--pressure--reactor settings, verifying actor/route identity, finite geometry, and initial nonoverlap. The final experiment layouts are listed in \cref{app:tab:layouts}.

On final PS-034/090 high-pressure layouts, the three gap/headway settings are 4\,m/1.9\,s, 2\,m/1.9\,s, and 2\,m/1\,s. The last removes strong first-step braking and early near-stops for both reactors in both scenes (main-paper Table~1). The same saved physical layout is used across these parameter variants, separating startup adaptation from changes in actor placement.

The controlled probes then separate basic response from recovery. Twenty-second steady-leader, braking, nonconflicting-adjacent, partial-intrusion, and queue tests verify target selectivity and positive following gaps. Their braking gaps are 2.070/2.000\,m and queue gaps 2.410/2.500\,m for IDM/Krauss. The additional 32\,s inputs in the main-paper figure test the full time course of braking and recovery (\cref{app:tab:recovery32}). Both start at 2.8\,m/s and brake at 4\,s. The moderate input decreases at 0.5\,m/s$^2$ to 1.3\,m/s by 7\,s, holds until 11\,s, and returns to 2.8\,m/s by 14\,s. The full-stop input brakes at 1\,m/s$^2$ until 6.8\,s, holds until 10\,s, then accelerates at 0.7\,m/s$^2$ until 14\,s. A 200\,m straight route and identical 3.511\,m by 1.516\,m footprints isolate longitudinal behavior, with 12\,m initial center spacing. Corridor ON/OFF selects the leader at all 129 updates and yields identical pure-following trajectories.

\begin{table*}[t]
\captionsetup{position=top,skip=3pt}
\caption{\textbf{Controller-probe recovery.} The 32\,s inputs are plotted in the main paper. Brake response is measured from leader braking at 4\,s; recovery is measured from leader restart at 11/10\,s for moderate/full-stop inputs. Recovery requires a speed error at most 0.2\,m/s for one second.}
\label{app:tab:recovery32}
\centering\small
\begin{tabular*}{\textwidth}{@{\extracolsep{\fill}}cccccc@{}}
\toprule
Reactor & Input & Min gap (m) & Brake response (s) & Recovery (s) & Leader selections\\
\midrule
\multicolumn{1}{c}{\multirow[c]{2}{*}{IDM}} & Moderate brake & 3.774 & 0.50 & 15.00 & 129/129\\
 & Full stop & 2.026 & 0.25 & 9.75 & 129/129\\
\multicolumn{1}{c}{\multirow[c]{2}{*}{Krauss}} & Moderate brake & 3.408 & 3.50 & 4.00 & 129/129\\
 & Full stop & 2.076 & 2.25 & 5.50 & 129/129\\
\bottomrule\end{tabular*}

\end{table*}

\subsection{All final configurations and repeated pressure}
\begin{figure*}[t]
\centering
\includegraphics[width=.90\textwidth,trim=0 27 0 8,clip]{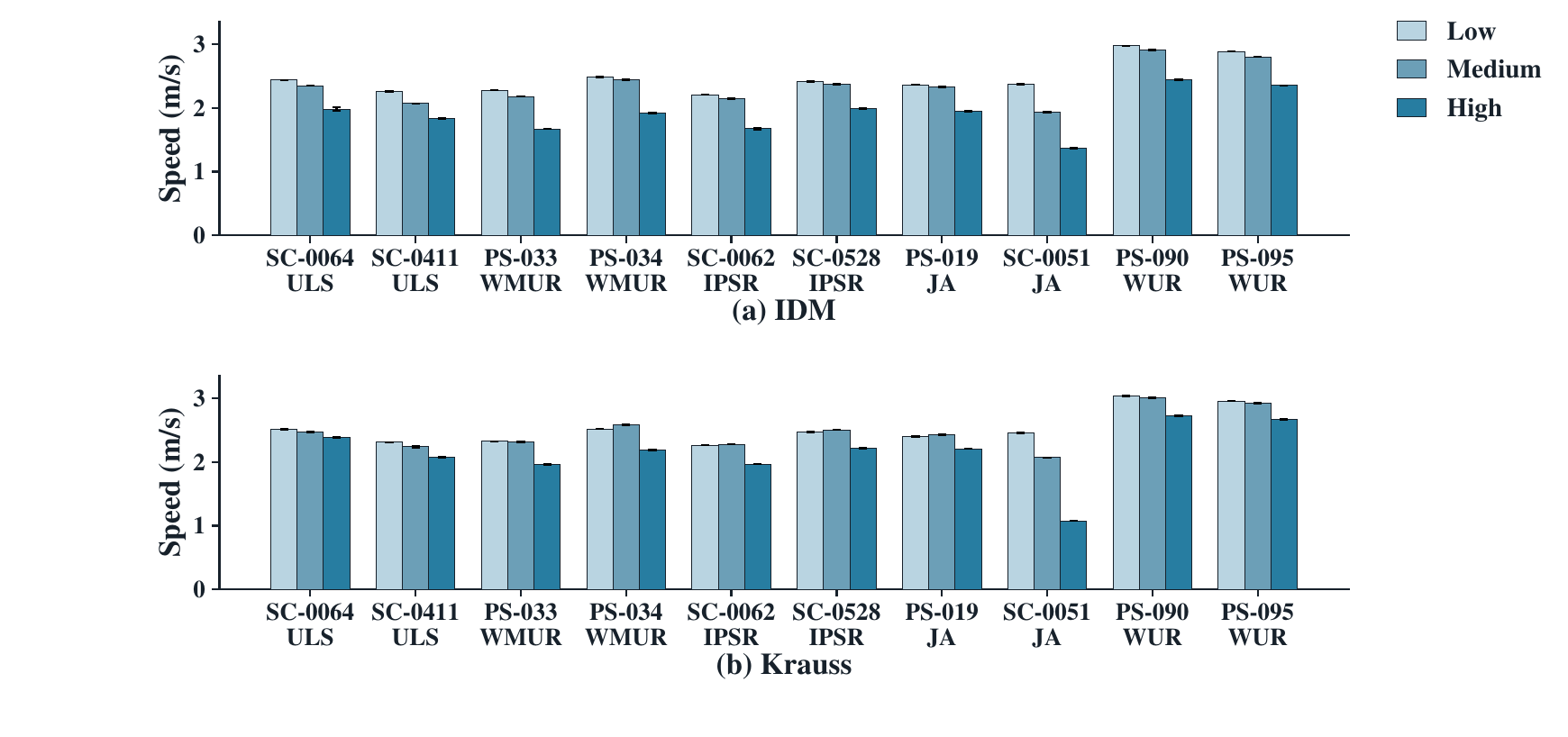}
\caption{\textbf{Pressure verification across all ten scenes.} First-10-second background displacement speed, mean $\pm$ sample SD across five rule seeds for every pressure and reactor. SDs are small in many cells. High-pressure speed is lower than low-pressure speed in all 100 same-seed comparisons; medium pressure retains scene-specific behavior.}
\label{app:fig:pressure}
\end{figure*}

The 300 rule runs cover every scene, pressure, reactor, and seed. \Cref{app:tab:credibility} distinguishes initial checks from later interaction events. All 150 physical IDM/Krauss initial-state/route pairs match; none of the 110 eligible oncoming runs mislabels ego as a same-direction leader. \Cref{app:fig:pressure} compares pressure levels across all ten scenes. Original diagnostics cover 270 runs; 30 SC-0051 diagnostic reproductions agree with saved trajectories to $10^{-5}$\,m and supplement those records without adding main-matrix samples.

\begin{table*}[t]
\captionsetup{position=top,skip=3pt}
\caption{\textbf{Full-configuration operational checks.} There are 30 rule runs per scene. HB: first-step acceleration below $-3.5$ m/s$^2$; NS: a speed interval below 0.2 m/s during the first 4 s. Event columns count runs.}
\label{app:tab:credibility}
\centering\small
\renewcommand{\arraystretch}{0.90}
\setlength{\tabcolsep}{4pt}
\begin{tabular*}{\textwidth}{@{\extracolsep{\fill}}llllllll@{}}
\toprule
\multicolumn{1}{c}{Class} & \multicolumn{1}{c}{Scene} & \multicolumn{1}{c}{Runs} & \multicolumn{1}{c}{Rear$\to$ego} & \multicolumn{1}{c}{Initial HB} & \multicolumn{1}{c}{BG overlap} & \multicolumn{1}{c}{Early NS} & \multicolumn{1}{c}{Intrusion}\\
\midrule
\multicolumn{1}{c}{\multirow[c]{2}{*}{ULS}} & SC-0064 & 30 & 30 & 0 & 0 & 0 & 0\\
 & SC-0411 & 30 & 30 & 0 & 0 & 3 & 20\\
\multicolumn{1}{c}{\multirow[c]{2}{*}{WMUR}} & PS-033 & 30 & 30 & 0 & 0 & 0 & 0\\
 & PS-034 & 30 & 30 & 0 & 0 & 0 & 0\\
\multicolumn{1}{c}{\multirow[c]{2}{*}{IPSR}} & SC-0062 & 30 & 30 & 0 & 0 & 0 & 0\\
 & SC-0528 & 30 & 30 & 0 & 0 & 0 & 0\\
\multicolumn{1}{c}{\multirow[c]{2}{*}{JA}} & PS-019 & 30 & 30 & 0 & 0 & 0 & 0\\
 & SC-0051 & 30 & 30 & 0 & 0 & 10 & 10\\
\multicolumn{1}{c}{\multirow[c]{2}{*}{WUR}} & PS-090 & 30 & 30 & 0 & 0 & 0 & 0\\
 & PS-095 & 30 & 30 & 0 & 0 & 0 & 0\\
\bottomrule\end{tabular*}

\end{table*}

\Cref{app:tab:probe} aggregates the same audit over the 300 rule runs, and \cref{app:tab:rollout} breaks the 1,800 rollouts down by policy.

\begin{table*}[!t]
\begin{minipage}[t]{\dimexpr(\textwidth-\columnsep)/2\relax}
\captionsetup{position=top,skip=3pt}
\caption{\textbf{Closed-loop credibility summary.} Each reactor has 150 rule runs. Oncoming checks exclude intrusions; braking follows \cref{app:tab:credibility}. Pressure checks pair high/low startup speeds.}
\phantomsection
\label{app:tab:probe}
\centering\small
\renewcommand{\arraystretch}{0.90}
\setlength{\tabcolsep}{4pt}
\begin{tabular*}{\linewidth}{@{\extracolsep{\fill}}lrr@{}}
\toprule
\multicolumn{1}{c}{Credibility check} & \multicolumn{1}{c}{IDM} & \multicolumn{1}{c}{Krauss}\\
\midrule
Rear follower selects ego & 150/150 & 150/150\\
Oncoming leader-label errors & 0/55 & 0/55\\
First-step strong-braking runs & 0/150 & 0/150\\
Sampled BG-overlap runs & 0/150 & 0/150\\
Expected high/low pressure & 50/50 & 50/50\\
\bottomrule
\end{tabular*}
\end{minipage}\hfill
\begin{minipage}[t]{\dimexpr(\textwidth-\columnsep)/2\relax}
\captionsetup{position=top,skip=3pt}
\caption{\textbf{Rollout outcomes per policy.} Each policy contributes 300 matched runs; the rule reference contributes the 300 shared runs. Rates are percentages of 300; the 703 collisions equal the pooled entry of the main rollout table.}
\phantomsection
\label{app:tab:rollout}
\centering\small
\renewcommand{\arraystretch}{0.90}
\setlength{\tabcolsep}{4pt}
\begin{tabular*}{\linewidth}{@{\extracolsep{\fill}}lrr@{}}
\toprule
\multicolumn{1}{c}{Policy} & \multicolumn{1}{c}{Collisions} & \multicolumn{1}{c}{Rate (\%)}\\
\midrule
Rule & 0 & 0.0\\
UniAD & 41 & 13.7\\
\mbox{WA-JEPA} & 35 & 11.7\\
LTF & 224 & 74.7\\
DiffusionDrive & 191 & 63.7\\
OneVL & 212 & 70.7\\
\midrule
\multicolumn{1}{c}{Total} & 703 & --\\
\bottomrule
\end{tabular*}
\end{minipage}
\end{table*}

SC-0051/high has early conflict-related stopping in both reactors, with five persistent rule standstills under Krauss. SC-0411 medium/high has local-intrusion responses; three Krauss-medium runs have early near-stops. These later interactions remain separate from first-step compatibility. With operational traffic established, the following calculations quantify changes under ego-policy replacement.

\section{Calculation details and processing order}
\label{app:methods}
The main-paper metrics share the following explicit processing chain. This section retains the complete controller updates and signal/statistical definitions; the preceding sections specify their traffic geometry and parameter settings.

\subsection{Controller outputs and actual motion}
\label{app:detail_traffic}
\paragraph{IDM: target acceleration and constrained motion.}
After target selection, let $v_f$, $v_l$, and $g$ denote follower speed, leader speed along the follower route, and net footprint gap. Writing $[x]_+=\max(x,0)$, the implemented IDM law~\cite{treiber2000congested} is
\begin{equation}
\begin{aligned}
s^*&=s_0+\left[v_fT+\frac{v_f(v_f-v_l)}{2\sqrt{a_{\rm I}b_{\rm I}}}\right]_+,\\
F_{\rm I}&=a_{\rm I}\!\left[1-\left(\frac{v_f}{v_0}\right)^\delta
-\left(\frac{s^*}{\max(g,10^{-3})}\right)^2\right].
\end{aligned}
\label{app:eq:idm}
\end{equation}
Here $s^*$ is the desired gap: the headway term $v_fT$ and relative-speed term increase braking demand as the follower approaches its leader. The parameters $s_0,T,a_{\rm I},b_{\rm I},\delta$ denote standstill gap, desired headway, free acceleration, comfortable deceleration, and the free-flow exponent. Formal runs use $s_0=2$\,m, $T=1$\,s, $a_{\rm I}=2$\,m/s$^2$, $b_{\rm I}=4$\,m/s$^2$, and $\delta=4$; desired speed $v_0$ and speed cap $v_{\max}$ follow the saved vehicle-role configuration. Without a leader, the gap term is absent.

The controller then imposes footprint-based braking and motion constraints. For the minimum active reaction gap $\widehat g$, its brake ceiling is $L=-6$\,m/s$^2$ when $\widehat g\leq1.5$\,m, $L=-4(3-\widehat g)/1.5$\,m/s$^2$ when $1.5<\widehat g<3$\,m, and $L=+\infty$ otherwise. Thus $a^{\rm req}=\min(F_{\rm I},L)$ also accounts for nearby intrusions/cut-ins. Let $\operatorname{clip}(x,l,u)$ truncate $x$ to $[l,u]$. For step $h=0.25$\,s, ordinary updates apply
\begin{equation}
\begin{aligned}
a^{\rm cap}_k&=\operatorname{clip}(a^{\rm req}_k,-b_k,a_+),\\
a^{\rm cmd}_k&=a^{\rm cmd}_{k-1}+\operatorname{clip}
 (a^{\rm cap}_k-a^{\rm cmd}_{k-1},-j_+h,j_+h),\\
v^+_{f,k}&=\min\{v_{\max},[v_{f,k}+ha^{\rm cmd}_k]_+\}.
\end{aligned}
\label{app:eq:idm_update}
\end{equation}
The update limits are $a_+=1$\,m/s$^2$ and $j_+=1.8$\,m/s$^3$. The deceleration limit $b_k$ is 4\,m/s$^2$ normally and 6\,m/s$^2$ at the emergency gap; initial and emergency updates set $a^{\rm cmd}_k=a^{\rm cap}_k$ directly. Equation~\eqref{app:eq:idm_update} distinguishes the motion cap $a_+$ from the IDM coefficient $a_{\rm I}$ in \cref{app:eq:idm}.

\paragraph{Krauss: safe speed and reachable speed.}
With the route-projected leader speed clamped to $v_l\gets[v_l]_+$, Krauss~\cite{krauss1997metastable} computes a safe-speed ceiling and selects the smallest admissible next speed:
\begin{equation}
\begin{aligned}
F_{\rm K}&=\left[v_l+
\frac{[g-g_{\min}]_+-v_l\tau}{v_f/b_{\rm K}+\tau}\right]_+,\\
v^+_{f,k}&=\min\{v_0,v_{\max},v_{f,k}+a_{\rm K}h,F_{\rm K}\}.
\end{aligned}
\label{app:eq:krauss}
\end{equation}
Here the minimum gap is $g_{\min}=2$\,m, reaction time $\tau=1$\,s, acceleration parameter $a_{\rm K}=1$\,m/s$^2$, and braking parameter $b_{\rm K}=4$\,m/s$^2$. The acceleration-reachable speed limits recovery, while $F_{\rm K}$ reduces speed when the leader/gap requires it. Set $F_{\rm K}=+\infty$ without a leader. Slow-down noise is zero ($\sigma=0$); the IDM jerk bound is not applied to Krauss.

Both reactors move along the configured route using trapezoidal distance $h(v_f+v_f^+)/2$; route-end continuation, explicit yielding, and collision latching operate in the scene update. Consequently, the logged actual acceleration is $a_f^{\rm log}=(v_f^{\rm next}-v_f)/h$ after that update, rather than the raw output $F_{\rm I}$ or $F_{\rm K}$. This distinction motivates the controller/actual-response checks below.

\subsection{Multiscale traffic-response analysis}
\label{app:detail_analysis}
\paragraph{Fixed analysis thresholds.}
All thresholds are fixed before analysis and applied identically to policy and rule runs. \Cref{app:tab:thresholds} lists them, including the two pairs used by the main matrix and the lane-change matrix.

\begin{table}[t]
\captionsetup{position=top,skip=3pt}
\caption{\textbf{Analysis thresholds.} The lane-change matrix uses its own near-stop and standstill pair because its seven-vehicle queue reaches lower speeds; all other results use the main-matrix pair.}
\label{app:tab:thresholds}
\centering\small
\renewcommand{\arraystretch}{0.95}
\setlength{\tabcolsep}{4pt}
\begin{tabular*}{\linewidth}{@{\extracolsep{\fill}}lll@{}}
\toprule
\multicolumn{1}{c}{Quantity} & \multicolumn{1}{c}{Main matrix} & \multicolumn{1}{c}{Lane change}\\
\midrule
Ego-speed change gate $u$ & 0.05 m/s & 0.05 m/s\\
Follower-accel.\ gate $a_0$ & 0.05 m/s$^2$ & 0.05 m/s$^2$\\
Near-stop share threshold & 0.8 m/s & 1.0 m/s\\
Standstill threshold & 0.2 m/s & 0.1 m/s\\
CWT band & 2--4 s & 2--4 s\\
\bottomrule
\end{tabular*}
\end{table}

\paragraph{Matched records and observation phases.}
Condition $c$ fixes scene, traffic, reactor, and seed. Policy $p$ and rule $r$ start from the same saved initial traffic. After initial-state checks, matching uses background identity, role, and absolute time. For vehicle $i$, let $\mathcal T_{i,p}$ and $\mathcal T_{i,r}$ be its sampled trajectory supports. The earliest collision time $t_c$ determines
\begin{equation}
\begin{aligned}
\mathcal T_i^{\rm main}&=\mathcal T_{i,p}\cap\mathcal T_{i,r}\cap\{t<t_c\},\\
\mathcal T_i^{\rm post}&=\mathcal T_{i,p}\cap\mathcal T_{i,r}\cap\{t\geq t_c\}.
\end{aligned}
\label{app:eq:support}
\end{equation}
For non-collision pairs, $t_c=+\infty$, so the main support is their common full observation. For collision pairs, \cref{app:eq:support} assigns the collision sample to the post-collision phase. These paired supports serve fleet and burden comparisons; CWT constructs its valid scales within each run's separate phases.

\paragraph{From controller input to actual following response.}
Continuous pre-collision controller records form common follower--time updates $\mathcal U_{p,c}$, with $N_{p,c}=|\mathcal U_{p,c}|$. Both runs must select ego as the same follower's longitudinal leader; intrusion and explicit yielding updates are excluded. A transition also requires consecutive valid control records and unchanged leader identity within each run; the pair is joined on follower identity and update time. Missing transitions do not contribute observations. At update index $k$, the logged changes are $\Delta v_e(k)=v_e(k)-v_e(k-1)$ and $\Delta a_f(k)=a_f^{\rm log}(k)-a_f^{\rm log}(k-1)$. To isolate the controller contribution of ego speed, fix current follower speed and gap:
\begin{equation}
\begin{aligned}
I_R(k)={}&F_R(v_f(k),g(k),v_e(k))\\
        &-F_R(v_f(k),g(k),v_e(k-1)).
\end{aligned}
\label{app:eq:isolation}
\end{equation}
Equation~\eqref{app:eq:isolation} substitutes only the leader-speed argument of \cref{app:eq:idm,app:eq:krauss}; $I_{\rm I}$ has acceleration units and $I_{\rm K}$ speed units. The formal IDM gate $G_{\rm I}$ requires $|\Delta a^{\rm req}|\geq0.01$\,m/s$^2$ and both $\Delta a^{\rm req}$ and $\Delta a_f$ to have the sign of $\Delta v_e$. Krauss uses $G_{\rm K}=\ind[\Delta a_f I_{\rm K}>0]$. With input gate $A_k=\ind[|\Delta v_e|\geq u]$ and actual-response gate $H_k=\ind[|\Delta a_f|\geq a_0]$,
\begin{equation}
E_{p,c}=\frac{\sum_{k\in\mathcal U_{p,c}}A_k}{N_{p,c}},\qquad
J_{p,c}=\frac{\sum_{k\in\mathcal U_{p,c}}A_kH_kG_R(k)}{N_{p,c}}.
\label{app:eq:response_rates}
\end{equation}
Thus $E$ measures input occurrence and $J$ joint direction-aligned responses on the same updates; $C=J/E$ is the conditional proportion when $E>0$. Main thresholds are $u=0.05$\,m/s and $a_0=0.05$\,m/s$^2$. Rule rates use identical support, giving $\Delta J_{p,c}=J_{p,c}-J_{r,c}^{(p)}$. The isolation ablation compares full-output and $I_R$ alignment, with a $0.01$\,m/s$^2$ magnitude gate for isolated IDM inputs.

\paragraph{From trajectories to fleet metrics.}
World positions are interpolated to an $h=0.25$\,s grid without crossing invalid internal gaps and projected onto the saved directed route, giving progress $s_i[k]$. Nonfinite samples and repeated timestamps are removed before interpolation. An internal gap exceeding $\max(1.75h_{\rm raw},h_{\rm raw}+0.10\,\mathrm{s})$, where $h_{\rm raw}$ is the median raw step, is rejected rather than bridged. Let $D_h$ be the centered difference $(x[k+1]-x[k-1])/(2h)$, with one-sided endpoints, and $S_3x[k]=(x[k-1]+x[k]+x[k+1])/3$, with endpoint replication. The implemented reconstruction is
\begin{equation}
\begin{aligned}
v_i&=S_3([D_hs_i]_+),\\
a_i&=S_3(D_hv_i),\qquad j_i=S_3(D_ha_i).
\end{aligned}
\label{app:eq:reconstruction}
\end{equation}
This ordering differentiates and smooths valid trajectories before restricting them to \cref{app:eq:support}. These reconstructed quantities serve fleet/CWT analysis; the preceding following analysis uses $a_f^{\rm log}$. For $n_i$ samples on a vehicle's common main support,
\begin{equation}
\begin{aligned}
\overline v_i&=\frac{1}{n_i}\sum_{k=1}^{n_i}v_i[k],\\
\operatorname{RMS}_i(x)&=\sqrt{\frac{1}{n_i}\sum_{k=1}^{n_i}x_i[k]^2},\quad x\in\{a,j\},\\
q_i(\nu)&=\frac{1}{n_i}\sum_{k=1}^{n_i}\ind[v_i[k]<\nu].
\end{aligned}
\label{app:eq:vehicle_metrics}
\end{equation}
The five reported metrics are $m_i\in\{\overline v_i,\operatorname{RMS}_i(a),\operatorname{RMS}_i(j),q_i(0.8),q_i(0.2)\}$. The latter two are low-speed and stop fractions, displayed as percentages; their contrasts use percentage points. For matched background set $\mathcal B_{p,c}$,
\begin{equation}
\begin{aligned}
M_{p,c}&=\frac{1}{|\mathcal B_{p,c}|}\sum_{i\in\mathcal B_{p,c}}m_{i,p,c},\\
\Delta M_{p,c}&=\frac{1}{|\mathcal B_{p,c}|}\sum_{i\in\mathcal B_{p,c}}
 (m_{i,p,c}-m_{i,r,c}^{(p)}).
\end{aligned}
\label{app:eq:fleet}
\end{equation}
The superscript $(p)$ specifies rule metrics on that policy's matched support. Equation~\eqref{app:eq:fleet} first computes each vehicle's RMS/fraction and then gives vehicles equal weight; ego is excluded. These differences produce the fleet result table and its phase, road-class, pressure, policy, and reactor summaries.

\paragraph{From speed segments to wavelet power.}
CWT analyzes non-collision and collision-separated speed segments independently. For each background vehicle--phase record $i$, subtract a least-squares linear trend to obtain $\widetilde v_i$. The complex Morlet wavelet~\cite{torrence1998wavelet} and continuous transform are
\begin{equation}
\begin{aligned}
\psi(\eta)&=\pi^{-1/4}\exp(\mathrm i\omega_0\eta)\exp(-\eta^2/2),\\
\mathcal W_i(\lambda,t_0)&=\frac{1}{\sqrt\lambda}\int\widetilde v_i(t)
 \psi^*\!\left(\frac{t-t_0}{\lambda}\right)\,dt.
\end{aligned}
\label{app:eq:morlet}
\end{equation}
Here $\lambda>0$ dilates the wavelet, $t_0$ translates it, and $*$ denotes complex conjugation. With $\omega_0=6$, period and discrete sample scale satisfy $P=\kappa ah$, where $\kappa=4\pi/(\omega_0+\sqrt{2+\omega_0^2})$ and $a=\lambda/h$. We evaluate 41 logarithmically spaced periods from 2 to 12\,s; the main band is 2--4\,s.

The actual convolution uses a finite, unit-energy kernel. For $H_a=\max(4,\lceil4a\rceil)$, its normalization and coefficients are
\begin{equation}
\begin{aligned}
w_a[n]&=\frac{\psi(n/a)}{\sqrt{\sum_{m=-H_a}^{H_a}|\psi(m/a)|^2}},\\
W_i(a,k)&=\sum_{n=-H_a}^{H_a}\widetilde v_i[k+n]w_a[n]^*.
\end{aligned}
\label{app:eq:discrete_cwt}
\end{equation}
This is \cref{app:eq:morlet}'s sampled kernel with finite-grid $L_2$ renormalization; the scale factor cancels in that normalization. Reflection padding uses $\min(n_i-1,\lceil4a_{\max}\rceil)$ samples per side. The transform returns $|W_i(a,k)|^2$ as local power. Scale $a$ excludes $r_a=\lceil\sqrt2a\rceil$ samples per edge and is retained only if $(n_i-2r_a)h\geq3P_a$. Let $\mathcal A_i(k)$ contain the valid 2--4\,s scales at $k$. Their envelope and effective support are
\begin{equation}
\begin{aligned}
\mathcal V_i&=\{k:|\mathcal A_i(k)|\geq3\},\\
P_i[k]&=\frac{\sum_{a\in\mathcal A_i(k)}|W_i(a,k)|^2}{|\mathcal A_i(k)|},
\quad k\in\mathcal V_i.
\end{aligned}
\label{app:eq:envelope}
\end{equation}
Thus edge-invalid samples do not enter the envelope statistics or exposure. Pool rule envelopes by group $\gamma$ (scene, pressure, reactor, and vehicle role), denoting this collection $\mathcal R_\gamma$. The shared candidate threshold is
\begin{equation}
\begin{aligned}
\theta_\gamma=\max\{&Q_{0.90}(\mathcal R_\gamma),\\
 &\operatorname{med}(\mathcal R_\gamma)
 +3\cdot1.4826\operatorname{MAD}(\mathcal R_\gamma)\}.
\end{aligned}
\label{app:eq:wavelet_threshold}
\end{equation}
Here $Q_{0.90}$ is the 90th percentile and MAD the median absolute deviation. The same $\theta_\gamma$ screens policy and rule envelopes. Candidates are local maxima at or above threshold, strictly exceeding at least one neighbor, with a reconstructed-speed range of at least 0.05\,m/s within $\pm1.5$\,s. Time-ordered candidates are retained at least 1\,s apart. Summing retained candidates gives $N$, while \cref{app:eq:envelope} determines
\begin{equation}
\begin{aligned}
E&=h\sum_i|\mathcal V_i|,\qquad R=\frac{6000N}{E},\\
\overline P&=\frac{h}{E}\sum_i\sum_{k\in\mathcal V_i}P_i[k].
\end{aligned}
\label{app:eq:rate}
\end{equation}
$E$ is effective vehicle-seconds, $R$ candidates per 100 effective vehicle-minutes, and $\overline P$ exposure-weighted band power. The main-paper figure displays both pooled statistics in physical units. Each small dot pools one seed across the same 60 scene--pressure--reactor conditions; the connected large dots use all five seeds together. For its 95\% intervals, resample the five seed blocks jointly across policies, recomputing the pooled ratios for all $5^5=3125$ ordered bootstrap samples; the endpoints are their 2.5th and 97.5th percentiles. These intervals describe seed variation over the fixed experiment matrix.

\paragraph{From post-collision samples to accumulated burden.}
For matched background vehicle--run record $i$, use the sample fractions in \cref{app:eq:vehicle_metrics} on $\mathcal T_i^{\rm post}$. Let $D_i=\max\mathcal T_i^{\rm post}-\min\mathcal T_i^{\rm post}$ and $\Delta q_i=q_{i,p}(\nu)-q_{i,r}^{(p)}(\nu)$. The observed exposure, accumulated excess, and normalized burden are
\begin{equation}
\begin{aligned}
E_{\rm post}&=\sum_iD_i,\qquad B_p(\nu)=\sum_i\Delta q_iD_i,\\
\widetilde B_p(\nu)&=\frac{60B_p(\nu)}{E_{\rm post}},\qquad\nu\in\{0.8,0.2\}.
\end{aligned}
\label{app:eq:burden}
\end{equation}
Multiplying each fraction difference by shared duration gives vehicle-seconds; the denominator converts this to excess vehicle-seconds per observed vehicle-minute. This compares accident and rule trajectories over shared absolute time. Unlike CWT's scale-valid exposure $E$, $E_{\rm post}$ uses common observed durations.

\paragraph{Seed aggregation and reported intervals.}
Write $c=(d,s)$, where $d$ indexes the 60 fixed scene--pressure--reactor configurations and $s$ the five seeds. Overall fleet estimates first aggregate within each seed:
\begin{equation}
\begin{aligned}
z_{p,s}&=\frac{1}{60}\sum_{d=1}^{60}\Delta M_{p,(d,s)},\\
\widehat\Delta_p&=\frac15\sum_{s=1}^{5}z_{p,s},\qquad
\mathrm{CI}_{95\%}=\widehat\Delta_p\pm t_{0.975,4}\frac{s_z}{\sqrt5}.
\end{aligned}
\label{app:eq:uncertainty}
\end{equation}
Here $s_z$ is the sample standard deviation of the five seed means and $t_{0.975,4}=2.776$. The result table reports $\widehat\Delta_p$ and this interval's half-width. Condition-specific intervals instead use that cell's five paired differences. Following rates pool valid updates, whereas CWT and burden statistics use the exposure weights in \cref{app:eq:rate,app:eq:burden}.

\subsection{Execution and analysis algorithms}
\Cref{app:alg:rollout} specifies the visual loop and log generation. \Cref{app:alg:analysis} then separates common trajectory support, pure-following updates, phase-wise wavelet support, and post-collision duration before aggregation. Shared wavelet thresholds are estimated from rule envelopes before screening either group.

\begin{algorithm}[t]
\caption{Visual closed-loop rollout}
\label{app:alg:rollout}
\small
\noindent\textbf{Input:} frozen condition $c$, ego policy $\pi$, initial state $S_0$, step $h$.\par
\noindent\textbf{Output:} configuration-indexed trajectory, control, and event logs.\par\smallskip
\begin{sflowcode}
\sline{Load scene, actor routes/states, seed, and adapter; set $k\gets0$.}
\sline{\textbf{while} the recorded termination condition is false \textbf{do}}
\sline[1]{Render camera observations from $S_k$ and assemble the policy's state/history inputs.}
\sline[1]{Obtain local plan $\tau_k$ from the rule planner or external policy interface.}
\sline[1]{Convert $\tau_k$ to ego acceleration and steering-rate commands.}
\sline[1]{Advance the shared state, invoking \cref{app:alg:background} for reactive traffic.}
\sline[1]{Save final states, controls, targets, collision/event records, and timestamps; increment $k$.}
\sline{\textbf{end while}}
\sline{\textbf{return} logs with configuration and route fingerprints.}
\end{sflowcode}
\end{algorithm}

\begin{algorithm}[t]
\caption{Matched multiscale post-analysis}
\label{app:alg:analysis}
\small
\noindent\textbf{Input:} indexed policy/rule logs, saved routes, response thresholds, wavelet settings.\par
\noindent\textbf{Output:} paired responses, phase-wise oscillations, subsequent burden, and seed summaries.\par\smallskip
\begin{sflowcode}
\sline{\textbf{for each} tested rollout $(p,c)$ \textbf{do}}
\sline[1]{Join its rule reference by scene, pressure, reactor, and seed; verify initial traffic.}
\sline[1]{Reconstruct valid route-based kinematics; match background ID, role, and absolute time.}
\sline[1]{Set $t_c$ to earliest collision, or $+\infty$; define common main/post supports (\cref{app:eq:support}).}
\sline[1]{Match valid pure-following updates; apply reactor-specific gates and compute response rates (\cref{app:eq:response_rates}).}
\sline[1]{\textbf{for each} matched background vehicle \textbf{do}}
\sline[2]{Compute main-support metrics, then accumulate equal-vehicle paired differences (\cref{app:eq:vehicle_metrics,app:eq:fleet}).}
\sline[2]{\textbf{if} common post-collision support exists \textbf{then} accumulate $\Delta q_iD_i$ and $D_i$ (\cref{app:eq:burden}).}
\sline[1]{\textbf{end for}}
\sline[1]{\textbf{for each} uncached vehicle segment in either run's own event phases \textbf{do}}
\sline[2]{Detrend; transform with the finite normalized Morlet kernel; cache scale-valid envelope/support (\cref{app:eq:discrete_cwt,app:eq:envelope}).}
\sline[1]{\textbf{end for}}
\sline{\textbf{end for}}
\sline{Estimate scene/pressure/reactor/role thresholds from designated rule envelopes (\cref{app:eq:wavelet_threshold}).}
\sline{Apply the same thresholds to both groups; extract candidates and sum count, exposure, and power once per unique run (\cref{app:eq:rate}).}
\sline{Aggregate fleet differences by seed for intervals; pool following updates and use the separate CWT/post-burden exposures.}
\sline{\textbf{return} results, denominators, and seed-level records.}
\end{sflowcode}
\end{algorithm}

The following checks vary thresholds and traffic context while retaining these processing rules.

\section{Response and numerical stability}
\label{app:sensitivity}
\begin{figure*}[t]
\centering
\includegraphics[width=.96\textwidth]{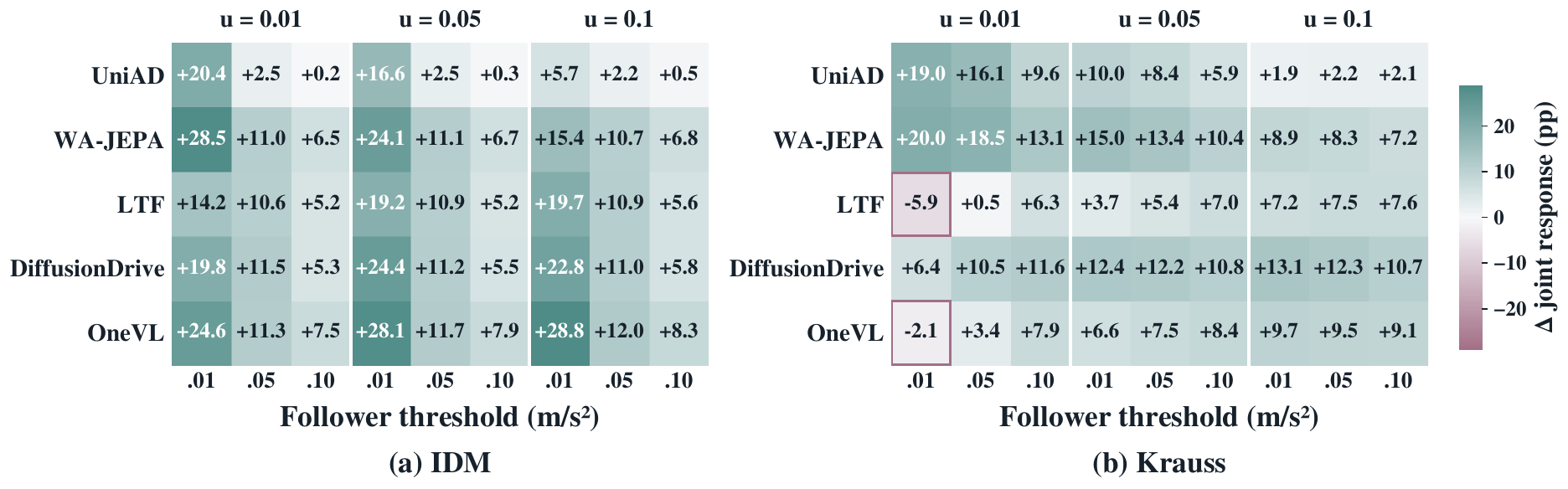}
\caption{\textbf{Two-dimensional response-threshold sensitivity.} Cell values are policy-minus-rule joint aligned-response differences in pp. Each three-column group fixes ego threshold $u$ (m/s); column labels give follower threshold $a_0$ (m/s$^2$). Both panels share one color scale. Mauve outlines mark negative cells; all values, including reverse directions, are retained.}
\label{app:fig:sensitivity}
\end{figure*}

The two thresholds vary independently: ego-speed change $u\in\{0.01,0.05,0.1\}$\,m/s and follower actual-acceleration change $a_0\in\{0.01,0.05,0.1\}$\,m/s$^2$. Matching and reactor-specific gates stay fixed. \Cref{app:fig:sensitivity} displays all 90 pooled policy--reactor--threshold cells; \cref{app:tab:followingqc} summarizes the underlying support and reconstruction checks.

\begin{table*}[t]
\captionsetup{position=top,skip=3pt}
\caption{\textbf{Following-support and reconstruction checks.} Common-update condition coverage and Krauss formula reconstruction. Fleet analysis uses its own trajectory support.}
\label{app:tab:followingqc}
\centering\small
\setlength{\tabcolsep}{4pt}
\begin{tabular*}{\textwidth}{@{\extracolsep{\fill}}lllll@{}}
\toprule
\multicolumn{1}{c}{Policy} & \multicolumn{1}{c}{IDM support} & \multicolumn{1}{c}{Krauss support} & \multicolumn{1}{c}{Krauss transitions} & \multicolumn{1}{c}{Mean residual (m/s)}\\
\midrule
UniAD & 125/150 & 135/150 & 10272 & 3.60e-08\\
WA-JEPA & 126/150 & 130/150 & 10801 & 5.72e-08\\
LTF & 125/150 & 135/150 & 4117 & 1.12e-07\\
DiffusionDrive & 125/150 & 135/150 & 5804 & 7.56e-08\\
OneVL & 124/150 & 135/150 & 5491 & 9.77e-08\\
Rule & -- & -- & 12700 & 2.53e-08\\
\bottomrule
\end{tabular*}

\end{table*}

\begin{figure*}[t]
\centering
\includegraphics[width=\textwidth]{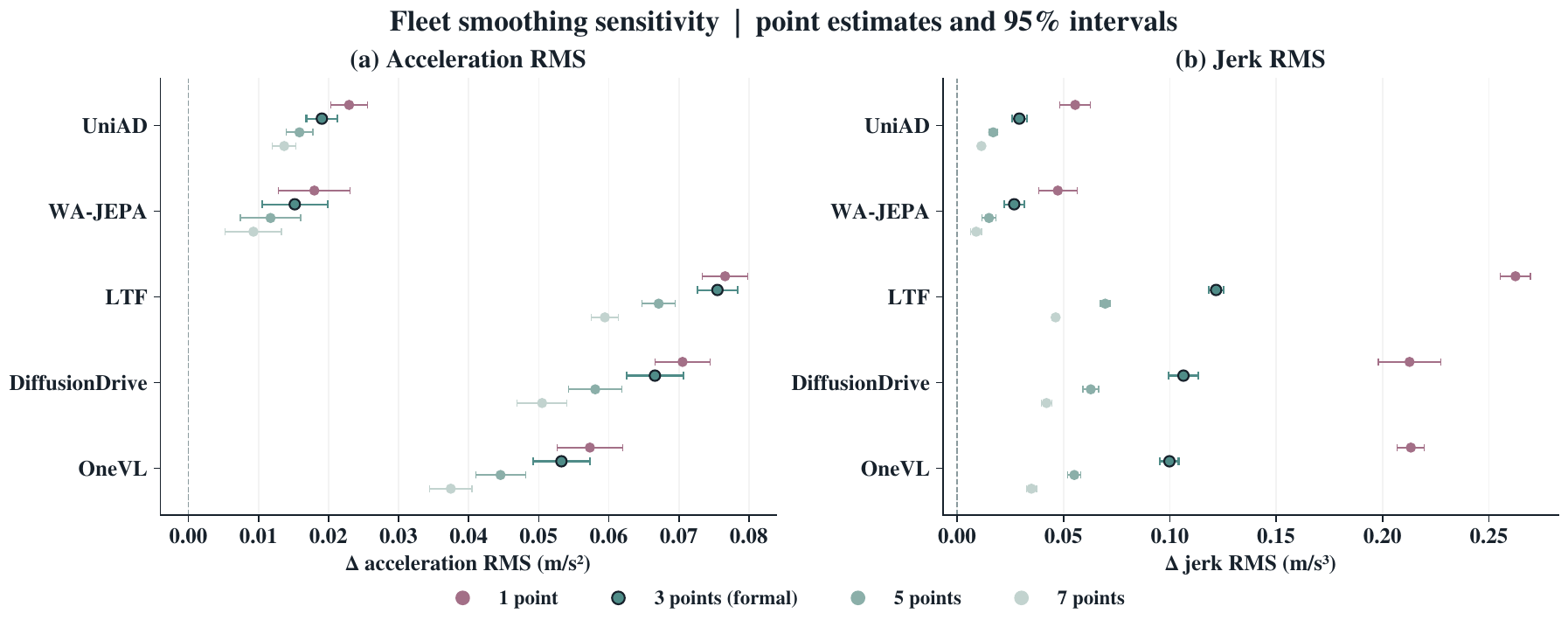}
\caption{\textbf{Fleet smoothing sensitivity.} Policy-minus-rule paired differences in background acceleration and jerk RMS for moving-average windows of 1, 3, 5, and 7 samples on the overall matched support. Points are means of five seed aggregates and horizontal bars are 95\% intervals. Outlined markers identify the formal 3-point setting.}
\label{app:fig:smoothingintervals}
\end{figure*}

The main 0.05/0.05 and strict 0.1/0.1 settings yield positive pooled differences in all ten policy--reactor groups. The permissive 0.01/0.01 setting gives negative Krauss--LTF and Krauss--OneVL differences. The full shared-update grid, seed rates, and 7,020 condition/threshold/measure interval records remain in the numerical data.

\Cref{app:tab:followingqc} reports common support and safe-speed reconstruction. Krauss residuals stay within 0.05\,m/s for all 49,185 valid transitions. These checks support the calculation behind the following response; the next section examines the traffic-level patterns and their seed variation.

\subsection{Reconstruction and smoothing}
We retain the same matched vehicles, absolute times, collision segmentation, differentiation, and equal-vehicle aggregation while varying the moving-average width at each reconstruction stage over 1 (no smoothing), 3 (formal), 5, and 7 samples (\cref{app:fig:smoothingintervals}). The formal setting reproduces all 7,500 stored fleet contrasts with maximum error $1.02\times10^{-15}$. Across five policies, two kinematic metrics, three temporal groups (all, non-collision, and pre-collision), and four widths, all 120 seed-level 95\% intervals have positive lower bounds. These overlapping summaries assess processing robustness rather than independent replications (\cref{app:tab:smoothing}).

\begin{table*}[t]
\captionsetup{position=top,skip=3pt}
\caption{\textbf{Reconstruction sensitivity.} Ranges span five policies on the main matched support. CI+ counts positive 95\% intervals across five policies, two kinematic metrics, and three temporal groups. CWT columns use the formal 2--4\,s band and threshold.}
\label{app:tab:smoothing}
\centering\small
\begin{tabular*}{\textwidth}{@{\extracolsep{\fill}}cccccc@{}}
\toprule
\shortstack{Filter\\samples} & \shortstack{$\Delta$ accel. RMS\\(m/s$^2$)} & \shortstack{$\Delta$ jerk RMS\\(m/s$^3$)} & \shortstack{Kinematic\\CI+ / 30} & \shortstack{$\Delta$ CWT rate\\(/100 veh-min)} & \shortstack{Power $\Delta>0$\\policies / 5}\\
\midrule
1 & +0.0180--+0.0766 & +0.0473--+0.2625 & 30/30 & +39.55--+120.69 & 5/5\\
3 & +0.0152--+0.0755 & +0.0269--+0.1218 & 30/30 & +39.52--+123.07 & 5/5\\
5 & +0.0117--+0.0671 & +0.0150--+0.0696 & 30/30 & +32.78--+114.64 & 5/5\\
7 & +0.0093--+0.0594 & +0.0090--+0.0463 & 30/30 & +19.42--+85.56 & 4/5\\
\bottomrule
\end{tabular*}
\end{table*}

\subsection{Wavelet bands and thresholds}
\begin{figure*}[t]
\centering
\includegraphics[width=\textwidth]{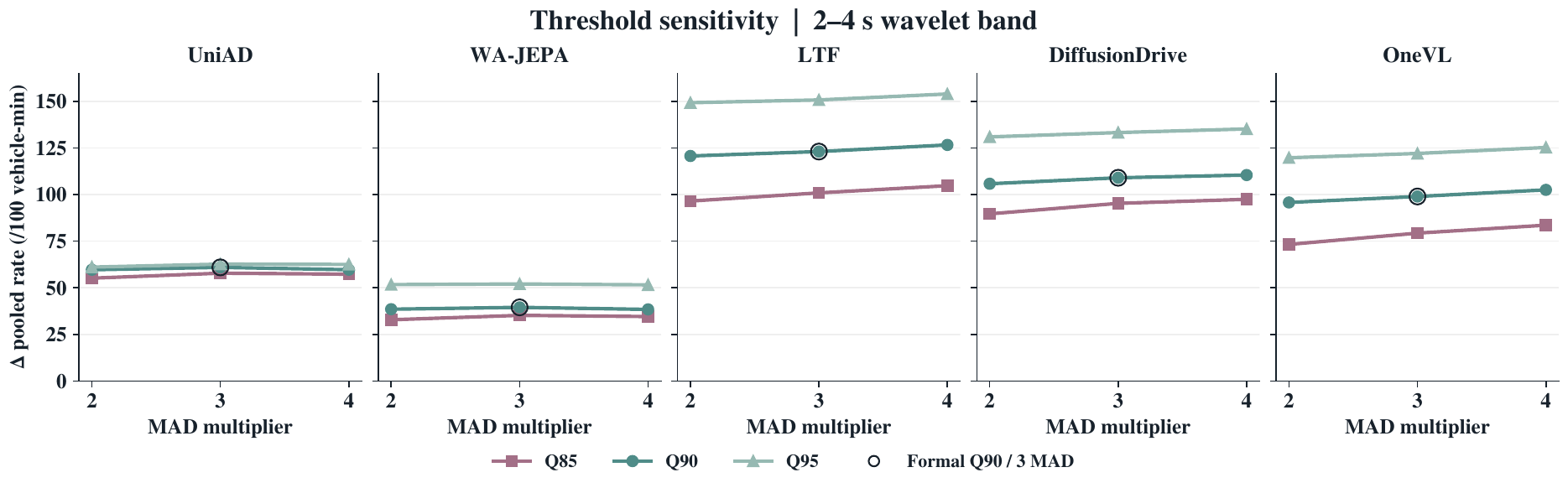}
\caption{\textbf{Wavelet threshold sensitivity.} Pooled policy-minus-rule candidate-rate differences in the 2--4\,s band for each combination of reference quantiles 0.85/0.90/0.95 and MAD multipliers 2/3/4. Curves use the formal 3-point smoothing setting; outlined points identify the formal Q90/3 MAD threshold. These pooled differences are distinct from the mean of seed-level differences.}
\label{app:fig:cwtthresholdprofiles}
\end{figure*}

We scan five period bands and nine shared-threshold rules: reference quantiles 0.85/0.90/0.95 crossed with robust multipliers 2/3/4. For each setting, thresholds are re-estimated from rule envelopes within scene, pressure, reactor, and role; both groups use that same threshold. The speed-range, 1\,s spacing, three-scale, three-cycle, and phase rules stay fixed. Formal pooled rates reproduce exactly (\cref{app:fig:cwtthresholdprofiles}). All 180 policy--threshold contrasts in the four bands starting at 2\,s remain positive, including 45/45 in the formal band (\cref{app:tab:bandscan}).

\begin{table*}[t]
\captionsetup{position=top,skip=3pt}
\caption{\textbf{Wavelet band and threshold sweep.} Rate counts use five policies $\times$ nine threshold rules; power is independent of the candidate threshold and is counted once per policy. Eligible-run ranges describe each policy's valid scale support.}
\label{app:tab:bandscan}
\centering\small
\begin{tabular*}{\textwidth}{@{\extracolsep{\fill}}ccccc@{}}
\toprule
Band (s) & Rate $\Delta>0$ / 45 & $\Delta$ rate range & Power $\Delta>0$ / 5 & Eligible runs / 300\\
\midrule
2--3 & 45/45 & +57.88--+172.45 & 5/5 & 261--283\\
2--4 & 45/45 & +32.86--+153.94 & 5/5 & 261--283\\
2--5 & 45/45 & +20.81--+143.73 & 3/5 & 261--283\\
2--6 & 45/45 & +8.10--+131.45 & 2/5 & 261--283\\
3--4 & 36/45 & -105.34--+168.26 & 4/5 & 1--154\\
\bottomrule
\end{tabular*}
\end{table*}

\begin{figure*}[t]
\centering
\includegraphics[width=.98\textwidth]{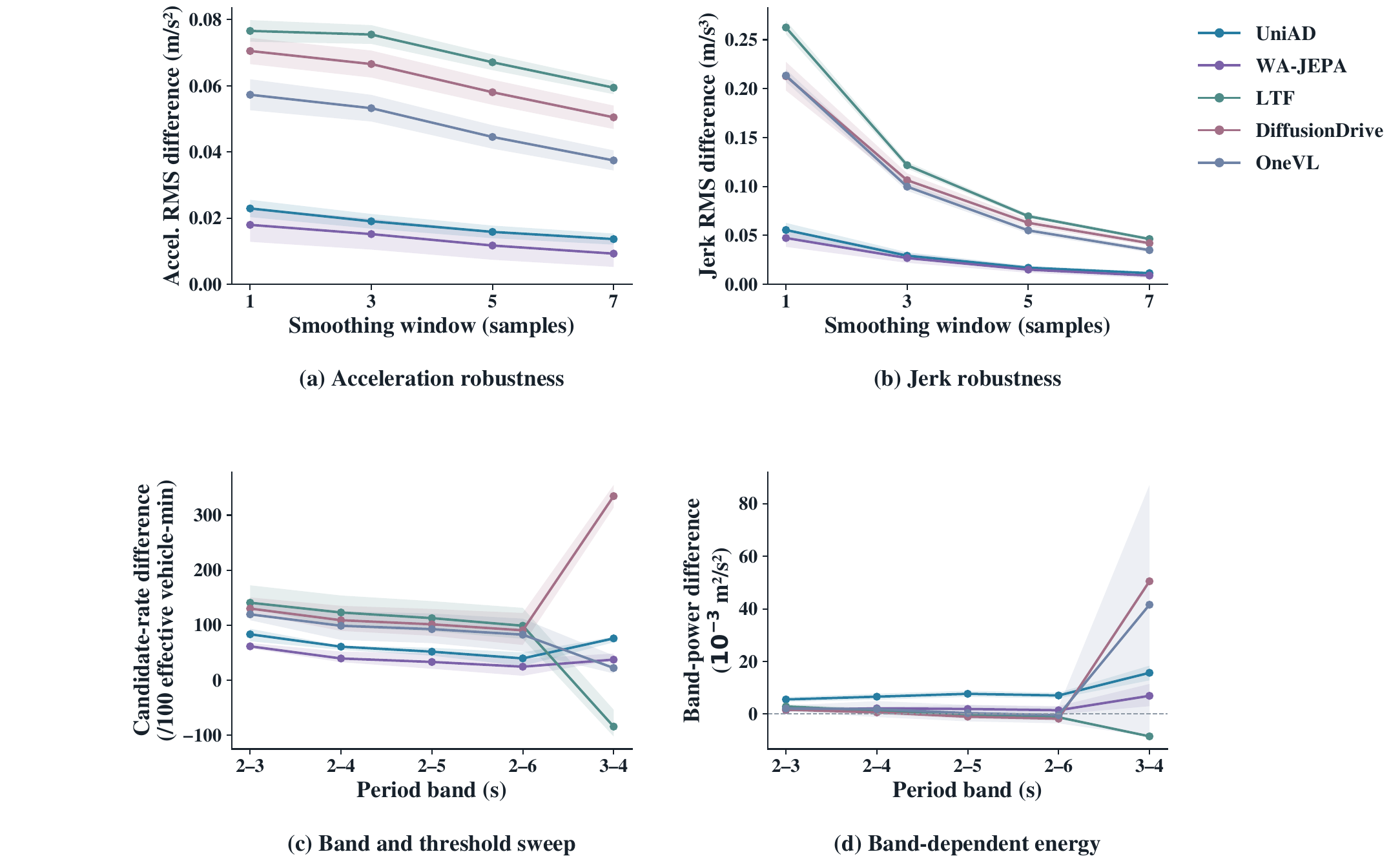}
\caption{\textbf{Processing robustness.} Shading shows five-seed 95\% intervals for fleet differences (a,b) and band power (d), and the range across nine threshold rules for candidate rates (c). Curves use P90/3MAD; candidate rates use pooled differences, except the 3--4\,s diagnostic uses available-seed means. Power intervals are omitted where five seeds lack valid support.}
\label{app:fig:numericalrobustness}
\end{figure*}

Power characterizes the selected time scales. All five pooled power contrasts are positive at 2--3 and 2--4\,s; LTF/DiffusionDrive reverse at 2--5\,s, with OneVL also reversing at 2--6\,s. At 7-point smoothing, LTF's 2--4\,s power contrast is $-0.000362$\,m$^2$/s$^2$, while its rate contrast stays positive. Formal-band seed-block rate intervals are positive for all five policies; power-difference intervals cross zero for DiffusionDrive and OneVL. These results distinguish robust rate changes from band-dependent intensity (\cref{app:fig:numericalrobustness}).

The 3--4\,s-only LTF diagnostic has valid support in just one run and one seed: 12.25 vehicle-seconds and zero candidates, versus 23,466 seconds in 215 rule runs. The available contrast is reported with its observed support; a five-seed interval is not defined for this stratum.

\subsection{Analytical sampling calibration}
\begin{figure*}[t]
\centering
\includegraphics[width=\textwidth]{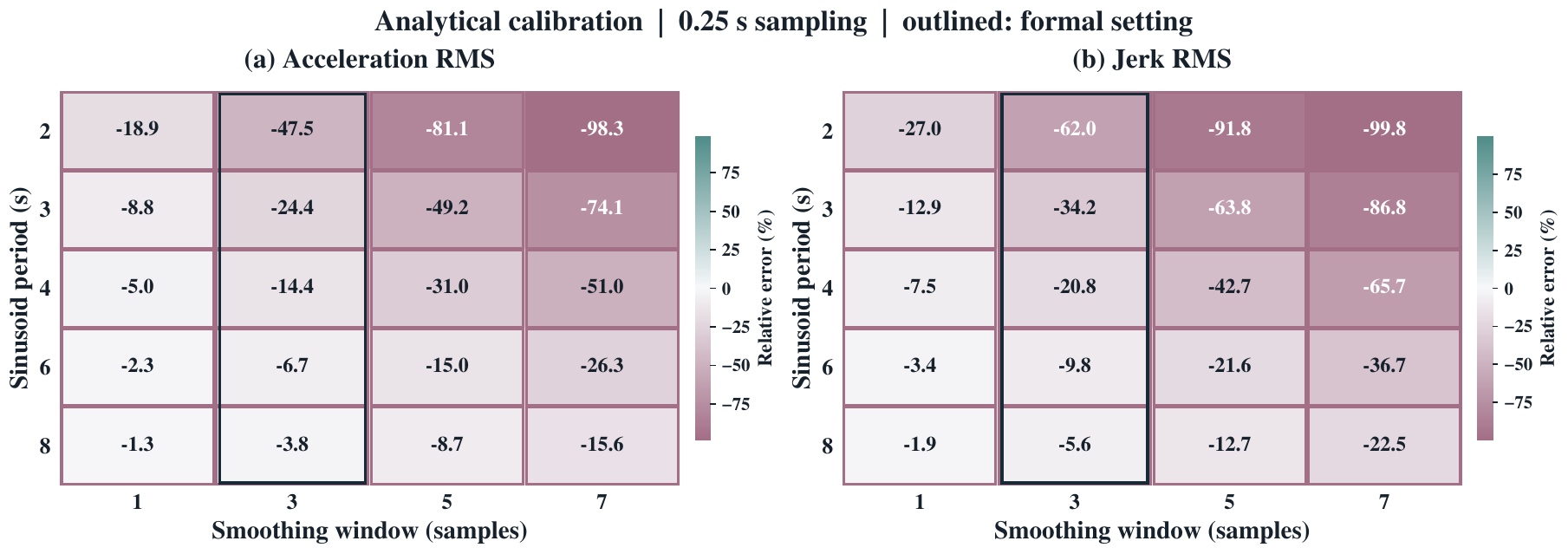}
\caption{\textbf{Analytical sampling and smoothing calibration.} Relative error of reconstructed acceleration and jerk RMS against known sinusoidal signals sampled at 0.25\,s. Rows vary the signal period and columns the smoothing window; negative values indicate underestimation. The outlined 3-point setting is used in the formal processing. These are synthetic analytical checks, not estimates from driving rollouts.}
\label{app:fig:analyticcalibration}
\end{figure*}

Known 96\,s position/speed signals with periods 2/3/4/6/8\,s are sampled at 0.05/0.1/0.25/0.5\,s. Morlet peak-period errors stay below 1\%; detrended constant/linear-speed power stays below $5.1\times10^{-31}$. Derivative/smoothing attenuation is measurable: for a 3\,s sinusoid at 0.25\,s and the formal 3-point processing, acceleration and jerk RMS underestimate their analytical values by 24.4\% and 34.2\%. The full paired sweep above verifies the direction and intervals of the measured contrasts across processing widths. These are analytical sampling checks (\cref{app:fig:analyticcalibration}); all formal visual rollouts retain the 0.25\,s execution step.

\subsection{Parameter and threshold sensitivity}
\label{app:parameter-sensitivity}
We report three diagnostics that read only the locked 1,800 runs; none regenerates a closed-loop trajectory. They differ in what they can support, and we keep the three claims separate.

\paragraph{Constraint occupancy.}
For each background update we count how often the logged acceleration lands on the positive cap, the $4$ or $6$\,m/s$^2$ deceleration bounds, or a jerk of $1.8$\,m/s$^3$. Table~\ref{app:tab:limits} reports update-weighted shares. The positive cap is reached in 0.7--2.1\% of updates and the jerk bound in 1.1--1.7\% of IDM updates; the deceleration bounds are reached in under 0.06\%. Krauss has no jerk bound and its \texttt{decel} enters the safe-speed formula rather than acting as an output clamp, so those entries are not applicable. These shares measure how often a constraint is occupied, not how much the result would move if its value changed; the jerk-bound samples still contribute 6.9\% (policy) and 9.1\% (rule) of the control-jerk sum of squares, so the tail is not negligible even when the rate is low.

\begin{table}[t]
\captionsetup{position=top,skip=3pt}
\caption{\textbf{Constraint occupancy in logged updates.} Update-weighted shares of background updates whose logged acceleration lands on each bound; tolerance $10^{-4}$\,m/s$^2$ for acceleration and $10^{-3}$\,m/s$^3$ for jerk. Krauss has no jerk bound, and its deceleration enters the safe-speed formula, so those cells are not applicable.}
\label{app:tab:limits}
\centering\footnotesize
\setlength{\tabcolsep}{2.5pt}
\begin{tabular*}{\linewidth}{@{\extracolsep{\fill}}llrrrr@{}}
\toprule
\multicolumn{1}{c}{Reactor} & \multicolumn{1}{c}{Arm} & \multicolumn{1}{c}{Updates} & \multicolumn{1}{c}{$+1$ (\%)} & \multicolumn{1}{c}{Jerk (\%)} & \multicolumn{1}{c}{$-4/-6$ (\%)}\\
\midrule
IDM & Policy & 363,246 & 1.05 & 1.65 & 0.000 / 0.055\\
IDM & Rule & 90,396 & 0.71 & 1.10 & 0.000 / 0.023\\
Krauss & Policy & 366,623 & 2.06 & n/a & n/a\\
Krauss & Rule & 95,962 & 1.52 & n/a & n/a\\
\bottomrule
\end{tabular*}
\end{table}

\paragraph{Corridor geometry on recorded states.}
Leader identity depends on the corridor half-width and the heading gate. Recomputing target selection on the saved states reproduces the logged choice in 99.99\% of strict pre-collision updates, which licenses the scan. Table~\ref{app:tab:corridorsens} varies the half-width over 1.6/1.8/2.0\,m and the gate over $30^\circ/45^\circ/60^\circ$ and reports the share of updates whose selected leader changes. Moving the gate alone changes at most 0.12\% of choices; moving the half-width by $\pm0.2$\,m changes 0.3--4.4\%. The selected leader sits a median 2.86\,m inside the boundary, and only 0.008--0.37\% of selections lie within 0.2\,m of it. This diagnostic fixes the recorded trajectory: it does not regenerate rollouts, and we do not use it to recompute fleet statistics.

\begin{table}[t]
\captionsetup{position=top,skip=3pt}
\caption{\textbf{Leader-identity change under corridor variants.} Share of strict pre-collision updates, among those reproducing the logged choice, whose selected leader changes when the corridor half-width and heading gate are varied on the saved states. P and R denote the policy and rule arms; K denotes Krauss.}
\label{app:tab:corridorsens}
\centering\footnotesize
\setlength{\tabcolsep}{2.5pt}
\begin{tabular*}{\linewidth}{@{\extracolsep{\fill}}cccccc@{}}
\toprule
\multicolumn{1}{c}{Half-width} & \multicolumn{1}{c}{Gate} & \multicolumn{1}{c}{IDM-P} & \multicolumn{1}{c}{IDM-R} & \multicolumn{1}{c}{K-P} & \multicolumn{1}{c}{K-R}\\
\midrule
1.6\,m & $30^\circ$ & 0.41\% & 0.44\% & 1.22\% & 4.41\%\\
1.6\,m & $45^\circ$ & 0.36\% & 0.32\% & 1.13\% & 4.29\%\\
1.6\,m & $60^\circ$ & 0.41\% & 0.36\% & 1.17\% & 4.32\%\\
1.8\,m & $30^\circ$ & 0.05\% & 0.12\% & 0.09\% & 0.11\%\\
1.8\,m & $45^\circ$ & 0\% & 0\% & 0\% & 0\%\\
1.8\,m & $60^\circ$ & 0.05\% & 0.04\% & 0.04\% & 0.03\%\\
2.0\,m & $30^\circ$ & 1.47\% & 2.19\% & 1.61\% & 1.72\%\\
2.0\,m & $45^\circ$ & 1.43\% & 2.07\% & 1.52\% & 1.61\%\\
2.0\,m & $60^\circ$ & 1.48\% & 2.12\% & 1.56\% & 1.64\%\\
\bottomrule
\end{tabular*}
\end{table}

\paragraph{Post-collision thresholds.}
The burden analysis uses near-stop and standstill thresholds of 0.8 and 0.2\,m/s. Holding the 700 pairs, vehicle identities, absolute windows, and reconstructed speeds fixed, we recompute the burden at 0.5/0.8/1.0 and 0.1/0.2/0.3\,m/s. Table~\ref{app:tab:burthensens} reports the six single-threshold values, from which all nine pairs follow because the two shares are computed independently. All five policies stay positive under every setting; the largest absolute change from the reported setting is 0.60 vehicle-seconds per observed vehicle-minute for the near-stop share and 0.53 for the standstill share. Some orderings between policies do change across thresholds, so we claim only that the sign of the excess burden is stable.

\begin{table}[t]
\captionsetup{position=top,skip=3pt}
\caption{\textbf{Post-collision burden under alternative thresholds.} Excess low-speed and stop time (vehicle-seconds per observed vehicle-minute) recomputed on the same 700 pairs at six single thresholds; the two shares are independent, so the reported pairs form a $3\times3$ grid. All entries are positive.}
\label{app:tab:burthensens}
\centering\small
\setlength{\tabcolsep}{3pt}
\begin{tabular*}{\linewidth}{@{\extracolsep{\fill}}lrrrrrr@{}}
\toprule
\multicolumn{1}{c}{\multirow{2}{*}{Policy}} & \multicolumn{3}{c}{Low-speed threshold} & \multicolumn{3}{c}{Standstill threshold}\\
\cmidrule(lr){2-4}\cmidrule(lr){5-7}
 & $<$0.5 & $<$0.8 & $<$1.0 & $<$0.1 & $<$0.2 & $<$0.3\\
\midrule
UniAD & 20.69 & 20.98 & 21.14 & 20.07 & 20.30 & 20.40\\
WA-JEPA & 20.41 & 20.98 & 21.28 & 18.97 & 19.48 & 19.86\\
LTF & 18.49 & 19.03 & 19.43 & 17.06 & 17.54 & 17.86\\
DiffusionDrive & 20.26 & 20.84 & 21.21 & 18.92 & 19.39 & 19.70\\
OneVL & 21.34 & 21.94 & 22.35 & 19.83 & 20.36 & 20.71\\
\bottomrule
\end{tabular*}
\end{table}

\subsection{Support coverage, scene robustness, and deployment effects}
\label{app:evidence}
\paragraph{Following-support coverage.}
Following-response estimates are conditional on common valid updates. Column $M$ of Table~\ref{app:tab:support} gives the share of a run's background updates in which both arms select the ego as leader; column $U$ gives the share that additionally enters the common valid support. Among ego-identity updates, 65--97\% enter the support ($U/M$); the remainder either lack a valid adjacent pair or fail the reactor-specific numerical check. Relative to all background updates $U$ is only 6.02--16.58\%, because most background vehicles never select the ego as leader. The complement of $U$ is therefore outside the estimand rather than discarded data, and the estimates describe responses on common pure-following updates rather than unconditional response probabilities over all vehicles.

\begin{table}[t]
\captionsetup{position=top,skip=3pt}
\caption{\textbf{Support coverage and leader-identity differences.} $M$: mean share of a run's background updates in which both arms select the ego as leader. $U$: share that additionally enters the common valid support used by the following-response analysis. $U/M$: retention among ego-identity updates. $\Delta$leader: share of matched strict pre-collision updates whose selected leader differs between arms.}
\label{app:tab:support}
\centering\footnotesize
\setlength{\tabcolsep}{1.5pt}
\begin{tabular*}{\linewidth}{@{\extracolsep{\fill}}llrrrrr@{}}
\toprule
\multicolumn{1}{c}{Policy} & \multicolumn{1}{c}{Reactor} & \multicolumn{1}{c}{\shortstack{$U$\\(\%)}} & \multicolumn{1}{c}{\shortstack{$M$\\(\%)}} & \multicolumn{1}{c}{\shortstack{$U/M$\\(\%)}} & \multicolumn{1}{c}{\shortstack{$\Delta$leader\\(\%)}} & \multicolumn{1}{c}{\shortstack{max\\(\%)}}\\
\midrule
UniAD & IDM & 11.92 & 14.72 & 81 & 6.01 & 24.51\\
UniAD & Krauss & 15.62 & 16.08 & 97 & 5.01 & 24.31\\
WA-JEPA & IDM & 12.84 & 18.90 & 68 & 2.17 & 14.05\\
WA-JEPA & Krauss & 16.58 & 18.90 & 88 & 1.76 & 11.18\\
LTF & IDM & 6.02 & 9.03 & 67 & 1.27 & 15.87\\
LTF & Krauss & 6.91 & 9.17 & 75 & 1.51 & 15.45\\
DiffusionDrive & IDM & 7.12 & 10.99 & 65 & 2.26 & 15.38\\
DiffusionDrive & Krauss & 9.63 & 11.78 & 82 & 2.34 & 17.58\\
OneVL & IDM & 6.66 & 9.28 & 72 & 2.58 & 21.35\\
OneVL & Krauss & 8.40 & 10.50 & 80 & 2.73 & 21.74\\
\bottomrule
\end{tabular*}
\end{table}

\paragraph{Leader identity.}
Leader identities also differ between matched runs, in 1.27--6.01\% of matched strict pre-collision updates on average and up to 24.5\% for individual pairs. The following-response metric therefore describes a pure-following subset; target changes lie outside it and are not captured by $J$.

\paragraph{Scene-level robustness.}
We remove one scene at a time, keeping every pressure, reactor, seed, and policy pairing, and recompute the four main contrasts. All $5\times4\times10=200$ values remain positive (Table~\ref{app:tab:loso}). We also resample whole scene blocks, both stratified by road class (all $4^5=1024$ ordered draws) and unstratified ($5\times10^4$ draws), carrying each drawn scene's full pressure, reactor, seed, and pairing set. Every 95\% interval stays above zero, and scene-level intervals are wider than seed-level ones, reflecting between-scene heterogeneity (\cref{app:tab:boot}). These intervals describe sensitivity to scene composition within the evaluated set; they are not confidence statements about unseen road networks.

\begin{table}[t]
\captionsetup{position=top,skip=3pt}
\caption{\textbf{Leave-one-scene-out ranges.} Each cell spans the ten folds for that policy; all entries remain positive.}
\label{app:tab:loso}
\centering\footnotesize
\setlength{\tabcolsep}{2pt}
\begin{tabular*}{\linewidth}{@{\extracolsep{\fill}}lrrrr@{}}
\toprule
\multicolumn{1}{c}{Policy} & \multicolumn{1}{c}{\shortstack{Jerk RMS\\(m/s$^3$)}} & \multicolumn{1}{c}{CWT rate} & \multicolumn{1}{c}{$B_{\rm low}$} & \multicolumn{1}{c}{$B_{\rm stop}$}\\
\midrule
UniAD & 0.019--0.033 & 52.9--69.7 & 15.9--25.5 & 15.3--24.6\\
WA-JEPA & 0.021--0.030 & 31.3--50.2 & 17.9--23.7 & 16.5--22.0\\
LTF & 0.115--0.130 & 109--136 & 18.0--19.8 & 16.6--18.2\\
DiffusionDrive & 0.094--0.115 & 93.3--124 & 19.4--22.4 & 17.9--20.8\\
OneVL & 0.095--0.107 & 88.7--119 & 21.1--23.2 & 19.6--21.5\\
\bottomrule
\end{tabular*}
\end{table}

\begin{table}[t]
\captionsetup{position=top,skip=3pt}
\caption{\textbf{Seed versus scene-block intervals.} 95\% percentile intervals for the jerk-RMS and near-stop burden contrasts; scene blocks carry each scene's full configuration set.}
\label{app:tab:boot}
\centering\footnotesize
\setlength{\tabcolsep}{2pt}
\begin{tabular*}{\linewidth}{@{\extracolsep{\fill}}lrrrr@{}}
\toprule
\multicolumn{1}{c}{\multirow{2}{*}{Policy}} & \multicolumn{2}{c}{Jerk RMS (m/s$^3$)} & \multicolumn{2}{c}{$B_{\rm low}$}\\
\cmidrule(lr){2-3}\cmidrule(lr){4-5}
 & seed & scene & seed & scene\\
\midrule
UniAD & 0.026--0.033 & 0.018--0.041 & 18.8--22.4 & 10.9--27.9\\
WA-JEPA & 0.022--0.032 & 0.016--0.038 & 19.3--22.7 & 14.5--26.3\\
LTF & 0.118--0.125 & 0.099--0.145 & 18.9--19.2 & 16.8--20.8\\
DiffusionDrive & 0.099--0.113 & 0.079--0.134 & 20.5--21.2 & 17.9--24.2\\
OneVL & 0.096--0.104 & 0.082--0.117 & 21.7--22.3 & 19.8--24.1\\
\bottomrule
\end{tabular*}
\end{table}

\paragraph{Ego outcomes beside traffic responses.}
Table~\ref{app:tab:egotraffic} places ego-level outcomes beside the traffic metrics so that the two dimensions are read separately. Collision rates span 11.7--74.7\%, and route-completion scores span 71.9--95.5\%; background jerk is reported as a paired policy-minus-rule contrast, CWT rates as absolute pooled estimates, and post-collision burden as collision-conditioned excess exposure relative to the matched rule reference, while collision counts are absolute outcomes of that policy. The two dimensions are not a single ranking: LTF collides more often than OneVL yet shows a smaller normalized near-stop burden, because the burden is estimated on a different, collision-conditioned sample.

\begin{table*}[t]
\captionsetup{position=top,skip=3pt}
\caption{\textbf{Ego outcomes and background-traffic responses by policy.} Collision counts are per 300 runs. Route score is the simulator route-completion fraction. Ego speed excludes post-collision standstill observation. The jerk-RMS column reports paired policy-minus-rule differences; CWT rate gives the absolute pooled rate for each policy; burden columns report collision-conditioned excess exposure relative to matched rule references and are undefined for the rule reference itself.}
\label{app:tab:egotraffic}
\centering\small
\setlength{\tabcolsep}{6pt}
\begin{tabular*}{\textwidth}{@{\extracolsep{\fill}}lrrrrrrr@{}}
\toprule
\multicolumn{1}{c}{Policy} & \multicolumn{1}{c}{Collisions} & \multicolumn{1}{c}{Route (\%)} & \multicolumn{1}{c}{Ego speed (m/s)} & \multicolumn{1}{c}{Jerk RMS diff (m/s$^3$)} & \multicolumn{1}{c}{CWT rate} & \multicolumn{1}{c}{$B_{\rm low}$} & \multicolumn{1}{c}{$B_{\rm stop}$}\\
\midrule
Rule & 0/300 & 99.60 & 2.146 & 0 & 106.72 & -- & --\\
UniAD & 41/300 & 95.51 & 2.425 & +0.0292 & 167.67 & 20.98 & 20.30\\
WA-JEPA & 35/300 & 95.30 & 2.614 & +0.0269 & 146.24 & 20.98 & 19.48\\
LTF & 224/300 & 71.87 & 3.555 & +0.1218 & 229.78 & 19.03 & 17.54\\
DiffusionDrive & 191/300 & 76.68 & 3.143 & +0.1064 & 215.72 & 20.84 & 19.39\\
OneVL & 212/300 & 76.04 & 3.297 & +0.0998 & 205.68 & 21.94 & 20.36\\
\bottomrule
\end{tabular*}
\end{table*}

\paragraph{Deployment effects.}
Two substitutions are not neutral, and we report what the logs can and cannot support. For OneVL, 1{,}565 of 11{,}378 ordinary and pre-collision outputs (13.8\%) reach the forward floor of 0.5\,m. Outputs contacting the floor are followed by lower acceleration ($-0.80$\,m/s$^2$) and larger absolute steering rate ($+0.11$\,rad/s) than those that do not, but the two groups also start from different states (1.08 versus 3.68\,m/s), so this is an association after deployment rather than an identified effect of the floor; pre-normalization outputs were not archived. For DiffusionDrive, all 12{,}456 saved candidate records contain a single candidate, so no multi-candidate comparison is possible; its results characterize the tested single-candidate deployment rather than every sampling configuration.
\subsection{Oscillation rates on common vehicle--time support}
\label{app:cwtcommon}
The main oscillation statistics normalize each run by its own phase-valid exposure, so the two arms of a pair contribute different vehicle--time sets. We therefore repeat the comparison on support that both arms actually share. For each background vehicle we rebuild the per-instant valid-scale mask of the 2--4\,s band from the saved envelopes, and keep a vehicle--time sample when at least three valid scales are common to both arms at the same absolute time. Candidates are the originally detected events whose peak time falls inside this support; detection, thresholds, smoothing, and minimum spacing are unchanged, so the diagnostic isolates the support convention rather than the detector. Exposure is $0.25$\,s per retained sample, matching the main analysis.

Table~\ref{app:tab:cwtcommon} reports the three requested quantities. All five policies keep a positive rate contrast on common support, and their raw candidate counts also exceed the rule reference. This matters because under the per-run convention four policies had \emph{fewer} raw candidates than the rule reference while showing higher normalized rates; on shared support that inversion disappears, so unequal per-run exposure denominators alone do not explain the observed rate differences, although support selection and phase-dependent signal processing remain relevant to their interpretation. Point estimates move substantially in both directions (UniAD $+1.6\%$, WA-JEPA $-18.9\%$, LTF $+45.1\%$, DiffusionDrive $+48.9\%$, OneVL $+63.9\%$), which we report rather than suppress. All fifteen 95\% intervals on this support---seed blocks ($5^5$ exact draws), road-class-stratified scene blocks ($4^5$), and unstratified scene blocks ($5\times10^4$)---exclude zero; the closest lower bound is WA-JEPA at $9.69$, about 30\% of its point estimate. Interval widths do not shrink uniformly: they narrow for WA-JEPA under all three schemes and widen slightly for UniAD and OneVL, because changing the support changes the estimand as well as its precision. An interval above zero does not require every replicate to be positive; under unstratified scene resampling the positive-replicate shares are 99.72\% (UniAD) and 99.78\% (WA-JEPA), and 100\% for the other three policies and for both exact schemes.

\begin{table*}[t]
\captionsetup{position=top,skip=3pt}
\caption{\textbf{Oscillation contrast under two support conventions.} Rates are candidates per 100 effective vehicle-minutes and all differences are policy minus rule; the raw count column is the candidate-count difference on common support. Intervals are 95\% percentile block-bootstrap bounds on the common-support rate difference, with one weight per block applied to both arms.}
\label{app:tab:cwtcommon}
\centering\small
\setlength{\tabcolsep}{5pt}
\begin{tabular*}{\textwidth}{@{\extracolsep{\fill}}lrrrrrr@{}}
\toprule
\multicolumn{1}{c}{\multirow{2}{*}{Policy}} & \multicolumn{1}{c}{\multirow{2}{*}{Per-run $\Delta R$}} & \multicolumn{1}{c}{\multirow{2}{*}{Common $\Delta R$}} & \multicolumn{1}{c}{\multirow{2}{*}{Common $\Delta N$}} & \multicolumn{3}{c}{Common-support 95\% interval}\\
\cmidrule(lr){5-7}
 & & & & Seed & Scene (strat.) & Scene (unstrat.)\\
\midrule
UniAD & +60.96 & +61.90 & +253 & [53.09, 70.89] & [38.45, 82.24] & [21.79, 98.38]\\
WA-JEPA & +39.52 & +32.06 & +129 & [25.17, 39.25] & [22.29, 41.84] & [9.69, 52.94]\\
LTF & +123.07 & +178.54 & +404 & [175.67, 181.49] & [135.54, 221.81] & [120.44, 252.24]\\
DiffusionDrive & +109.00 & +162.31 & +360 & [147.35, 178.25] & [146.78, 175.53] & [127.03, 210.59]\\
OneVL & +98.97 & +162.19 & +369 & [144.03, 179.89] & [127.07, 197.73] & [118.06, 224.33]\\
\bottomrule
\end{tabular*}
\end{table*}

Common support retains 92.9--98.7\% of a policy's own effective exposure but only 39.5--72.7\% of its rule counterpart's. Initialization pairing therefore does not imply equal valid vehicle--time on the two sides, and the two conventions answer slightly different questions.

\paragraph{Per-phase rates.}
Table~\ref{app:tab:cwtphase} splits the common-support contrast by phase. All entries are positive, but support is uneven: LTF has common exposure in only 6 of 224 pre-collision pairs and UniAD in 22 of 41, with net count differences of one candidate in both. Two pre-collision point estimates change sign relative to the per-run convention (UniAD $-47.24\to+3.57$; DiffusionDrive $-124.17\to+53.38$). Short pre-collision records often lack three valid scales, and absent exposure is not evidence of absent speed variation. We therefore report the phase split with its support counts rather than treating the phases as equally well measured.

\begin{table}[t]
\captionsetup{position=top,skip=3pt}
\caption{\textbf{Common-support oscillation contrast by phase.} Rate differences (candidates per 100 effective vehicle-minutes) with the number of pairs that have common exposure over the phase's run count. Phases follow the policy run's outcome; rule candidates keep their original transformation.}
\label{app:tab:cwtphase}
\centering\scriptsize
\setlength{\tabcolsep}{1.5pt}
\begin{tabular*}{\linewidth}{@{\extracolsep{\fill}}lrrr@{}}
\toprule
\multicolumn{1}{c}{Policy} & \multicolumn{1}{c}{No collision} & \multicolumn{1}{c}{Pre-collision} & \multicolumn{1}{c}{Post-collision}\\
\midrule
UniAD & +62.37 (238/259) & +3.57 (22/41) & +114.52 (25/41)\\
WA-JEPA & +22.76 (242/265) & +61.78 (16/35) & +104.00 (30/35)\\
LTF & +64.43 (59/76) & +14.41 (6/224) & +210.64 (214/224)\\
DiffusionDrive & +107.54 (79/109) & +53.38 (22/191) & +205.07 (184/191)\\
OneVL & +47.64 (49/88) & +101.29 (18/212) & +210.16 (207/212)\\
\bottomrule
\end{tabular*}
\end{table}

\section{Context and temporal consistency of traffic responses}
\label{app:results}
\subsection{Class, pressure, and seed variation}
\begin{figure*}[t]
\centering
\includegraphics[width=.96\textwidth,trim=0 5 0 6,clip]{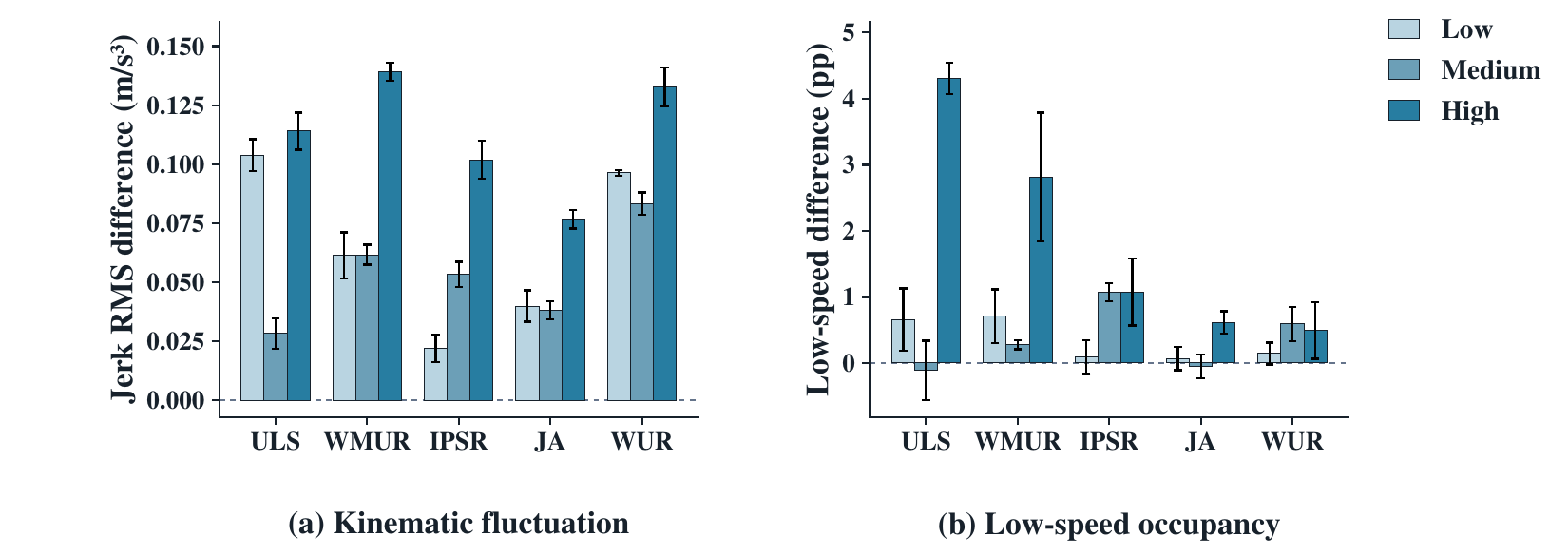}
\caption{\textbf{Class--pressure effects with seed uncertainty.} Paired background jerk-RMS and low-speed differences, mean $\pm$ 95\% $t$-intervals from five seed aggregates. Low-speed differences are pp. Classes are ULS, WMUR, IPSR, JA, and WUR; the dashed line denotes zero change.}
\label{app:fig:classci}
\end{figure*}

The main-paper fleet table establishes overall paired changes. Here, \cref{app:fig:classci} shows class--pressure uncertainty: each estimate averages 100 comparisons, with five-seed aggregate intervals. The pooled kinetic signal recurs across contexts, while low-speed occupancy varies more strongly by pressure and road class.

\subsection{Reactor-specific context}
\Cref{app:tab:reactorcontext} reports IDM/Krauss values side by side while averaging the five tested policies within each class--pressure cell. Each row summarizes 50 matched comparisons. This complements the pooled confidence intervals and retains both signs of speed/occupancy changes without listing every policy--scene cell; the complete policy--reactor and scene--policy results remain in the source tables.

\begin{table*}[t]
\captionsetup{position=top,skip=3pt}
\caption{\textbf{Reactor-specific fleet differences.} Each metric is shown as IDM / Krauss. Acceleration/jerk RMS are m/s$^2$/m/s$^3$, speed m/s; low/stop contrasts are pp. L/M/H denote pressure.}
\label{app:tab:reactorcontext}
\centering\small
\setlength{\tabcolsep}{5pt}
\begin{tabular*}{\textwidth}{@{\extracolsep{\fill}}ccccccc@{}}
\toprule
\multicolumn{1}{c}{Class} & \multicolumn{1}{c}{P} & \multicolumn{1}{c}{$\Delta a$ (m/s$^2$)} & \multicolumn{1}{c}{$\Delta j$ (m/s$^3$)} & \multicolumn{1}{c}{$\Delta v$ (m/s)} & \multicolumn{1}{c}{Low (pp)} & \multicolumn{1}{c}{Stop (pp)}\\
\midrule
\multicolumn{1}{c}{\multirow[c]{3}{*}{ULS}} & L & 0.053 / 0.070 & 0.089 / 0.118 & -0.001 / -0.024 & 0.588 / 0.726 & 0.546 / 0.491\\
 & M & 0.021 / 0.012 & 0.031 / 0.025 & 0.026 / 0.028 & -0.070 / -0.155 & 0.033 / -0.244\\
 & H & 0.064 / 0.074 & 0.112 / 0.116 & -0.101 / -0.055 & 5.315 / 3.300 & 4.597 / 2.203\\
\multicolumn{1}{c}{\multirow[c]{3}{*}{WMUR}} & L & 0.039 / 0.036 & 0.059 / 0.063 & -0.036 / -0.011 & 1.248 / 0.164 & 1.055 / 0.000\\
 & M & 0.039 / 0.040 & 0.057 / 0.066 & -0.005 / 0.002 & 0.512 / 0.041 & 0.403 / 0.015\\
 & H & 0.081 / 0.103 & 0.127 / 0.152 & -0.013 / 0.040 & 3.913 / 1.716 & 2.458 / 0.298\\
\multicolumn{1}{c}{\multirow[c]{3}{*}{IPSR}} & L & 0.013 / 0.013 & 0.020 / 0.024 & 0.024 / 0.009 & 0.185 / 0.000 & 0.144 / 0.000\\
 & M & 0.039 / 0.028 & 0.057 / 0.050 & 0.013 / 0.036 & 1.535 / 0.607 & 1.273 / 0.428\\
 & H & 0.052 / 0.063 & 0.096 / 0.107 & 0.047 / 0.118 & 2.061 / 0.090 & 1.135 / 0.031\\
\multicolumn{1}{c}{\multirow[c]{3}{*}{JA}} & L & 0.025 / 0.022 & 0.043 / 0.036 & 0.007 / -0.002 & 0.074 / 0.065 & 0.065 / 0.036\\
 & M & 0.013 / 0.032 & 0.016 / 0.060 & 0.031 / 0.028 & -0.027 / -0.077 & 0.449 / 0.838\\
 & H & 0.046 / 0.035 & 0.087 / 0.067 & 0.057 / 0.106 & 1.413 / -0.182 & 0.881 / -0.683\\
\multicolumn{1}{c}{\multirow[c]{3}{*}{WUR}} & L & 0.051 / 0.045 & 0.098 / 0.095 & 0.035 / 0.038 & 0.268 / 0.021 & 0.228 / 0.000\\
 & M & 0.065 / 0.039 & 0.091 / 0.075 & 0.022 / 0.055 & 1.095 / 0.085 & 0.823 / 0.009\\
 & H & 0.068 / 0.095 & 0.123 / 0.143 & 0.036 / 0.095 & 0.868 / 0.118 & 0.667 / 0.035\\
\bottomrule\end{tabular*}

\end{table*}

\subsection{Time phases, oscillations, and subsequent burden}
The main text reports the pooled phase contrasts and the per-class breakdown; this subsection therefore adds only the complementary temporal statistics and their denominators.

\Cref{app:tab:oscillationburden} summarizes the temporal statistics. CWT uses separately transformed phases and scale-valid exposure; post-collision burden uses common observed durations. The rule CWT rate is 106.717 per 100 effective vehicle-minutes and band power 0.005398\,m$^2$/s$^2$. Pooled rates and same-seed paired rate differences are distinct aggregations, both retained in the source data.

\begin{table*}[t]
\captionsetup{position=top,skip=3pt}
\caption{\textbf{Complementary temporal summaries.} CWT rate is per 100 effective vehicle-minutes; power m$^2$/s$^2$. Burdens are excess vehicle-seconds per common observed vehicle-minute. The three missing post-collision records belong to WA-JEPA.}
\label{app:tab:oscillationburden}
\centering\small
\setlength{\tabcolsep}{4pt}
\begin{tabular*}{\textwidth}{@{\extracolsep{\fill}}llllll@{}}
\toprule
\multicolumn{1}{c}{Policy} & \multicolumn{1}{c}{CWT rate} & \multicolumn{1}{c}{Band power} & \multicolumn{1}{c}{Post pairs} & \multicolumn{1}{c}{Low burden} & \multicolumn{1}{c}{Stop burden}\\
\midrule
UniAD & 167.67 & \textbf{0.012004} & 41 & \underline{20.98} & \underline{20.30}\\
WA-JEPA & 146.24 & \underline{0.007570} & 32 & \underline{20.98} & 19.48\\
LTF & \textbf{229.78} & 0.006628 & 224 & 19.03 & 17.54\\
DiffusionDrive & \underline{215.72} & 0.006027 & 191 & 20.84 & 19.39\\
OneVL & 205.68 & 0.007295 & 212 & \textbf{21.94} & \textbf{20.36}\\
\bottomrule
\end{tabular*}

\end{table*}

The exact pooled values and seed-block intervals behind the main-paper oscillation figure are reported in \cref{app:tab:cwtintervals}.

\begin{table}[t]
\captionsetup{position=top,skip=3pt}
\caption{\textbf{Pooled CWT estimates.} Seed-block bootstrap intervals behind the main figure. Rate: candidates per 100 effective vehicle-minutes; power: $10^{-3}$\,m$^2$/s$^2$.}
\label{app:tab:cwtintervals}
\centering\small
\setlength{\tabcolsep}{3pt}
\begin{tabular*}{\linewidth}{@{\extracolsep{\fill}}ccc@{}}
\toprule
\multicolumn{1}{c}{Policy} & \multicolumn{1}{c}{Rate [95\% CI]} & \multicolumn{1}{c}{Power [95\% CI]}\\
\midrule
Rule & 106.7 [103.5, 109.9] & 5.40 [5.28, 5.51]\\
UniAD & 167.7 [160.4, 173.8] & \textbf{12.00} [11.32, 12.87]\\
WA-JEPA & 146.2 [139.9, 152.7] & \underline{7.57} [7.16, 8.00]\\
LTF & \textbf{229.8} [220.7, 237.8] & 6.63 [6.15, 7.33]\\
DiffusionDrive & \underline{215.7} [205.5, 229.5] & 6.03 [5.63, 6.48]\\
OneVL & 205.7 [192.0, 221.4] & 7.30 [5.62, 9.39]\\
\bottomrule
\end{tabular*}

\end{table}

Rate uses total candidates divided by total effective exposure, while band power uses integrated energy divided by that same exposure; neither is an unweighted average of run-level ratios. Runs with no valid CWT support contribute no observations. Paired rate differences in the numerical archive instead average policy--rule contrasts within matched conditions, so they answer a different aggregation question from subtracting the two pooled rates.

The recurrence, context, and temporal checks complete the response evidence. The following controlled matrix extends the analysis to lane-changing traffic.

\begin{figure*}[t]
\centering
\includegraphics[width=.91\textwidth]{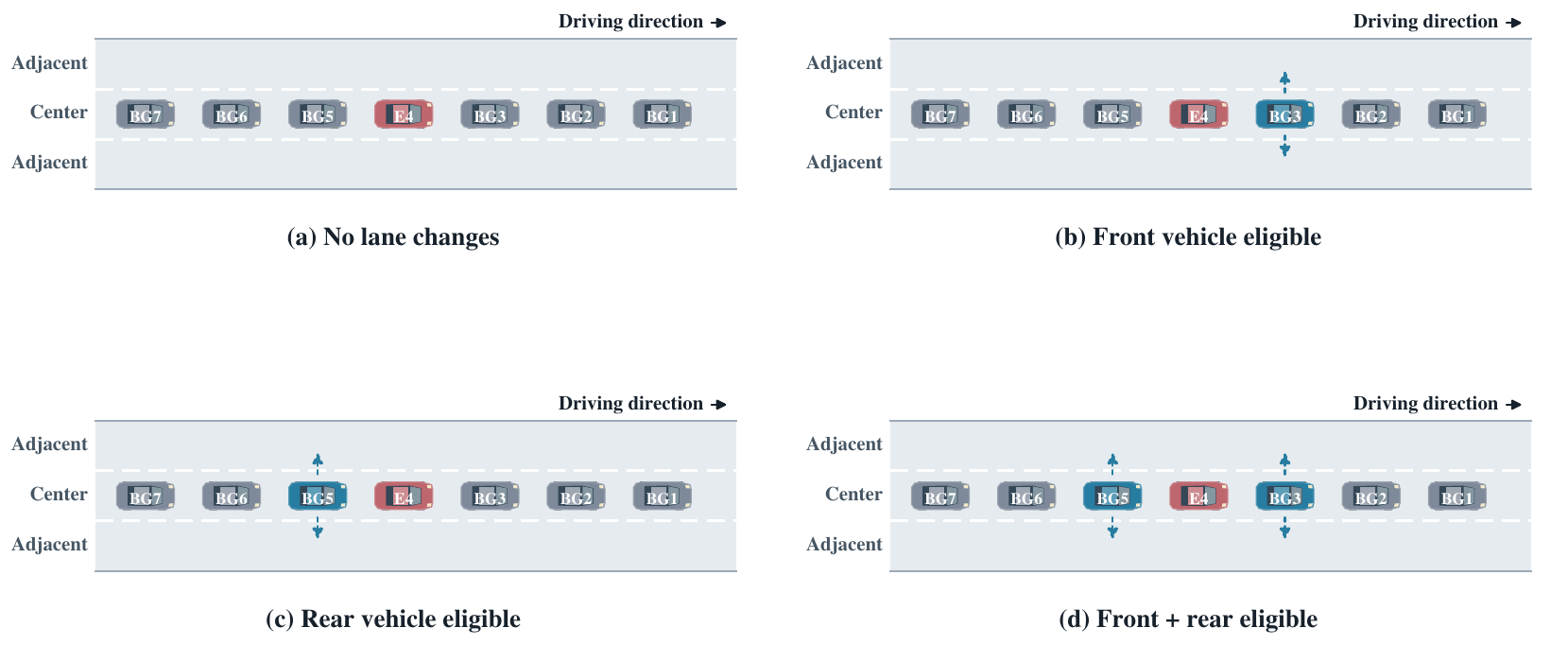}
\caption{\textbf{Seven-vehicle lane-change conditions.} The center lane contains BG1--BG3, ego E4, and BG5--BG7 from front to back. Blue vehicles are eligible targets; arrows show the adjacent-lane options. (a) No changes; (b) front target BG3; (c) rear target BG5; (d) both targets.}
\label{app:fig:lanechange_design}
\end{figure*}

\section{Supplementary lane-changing-background experiments}
\label{app:lanechange}
The main matrix tests policy replacement under the ten established scenes. This additional controlled matrix isolates a different condition: whether a specified vehicle immediately ahead of or behind the ego changes lanes, and how the resulting interaction varies with the ego policy. It is reported separately from the 1,800-run matrix.

\subsection{Seven-vehicle setup and change realization}
\begin{figure}[t]
\centering
\includegraphics[width=\linewidth]{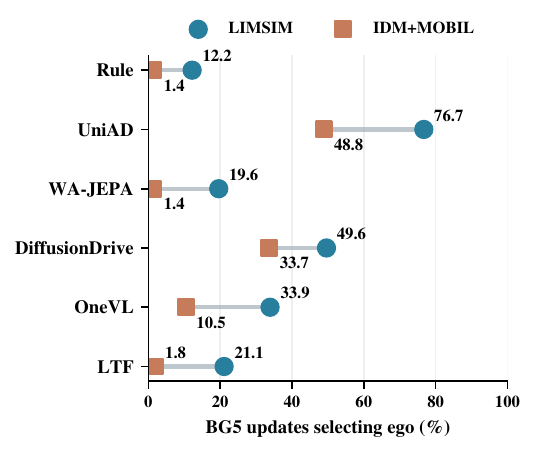}
\caption{\textbf{BG5 leader selection.} Share of BG5 updates in the rear-change condition whose selected longitudinal leader is the ego vehicle, pooled over scenes 044/090 and five seeds. Numbers give the exact percentages.}
\label{app:fig:bg5leader}
\end{figure}

We use two wide-road scenes (044 and 090), each configured with seven vehicles in the center lane. The ego occupies slot 4; BG3 is its nearest leader and BG5 its nearest follower. Four conditions disable lane changes, enable BG3, enable BG5, or enable both targets. The six ego policies (rule reference and five E2E policies) are evaluated over five seeds. Each background reactor is evaluated in 240 scheduled rollouts. \Cref{app:fig:lanechange_design} summarizes the four permissions; arrows indicate eligibility to change into an adjacent lane, not a prescribed change direction. The BG5 leader-selection comparison is shown in \cref{app:fig:bg5leader}.

Both variants use the same LimSim IDM longitudinal update and 1.8\,m/s$^3$ jerk bound. LimSim uses its native lane-change planner~\cite{wen2023limsim}. The second variant replaces that planner with an explicit MOBIL incentive/safety decision~\cite{kesting2007mobil} (politeness 0.25, incentive threshold 0.10\,m/s$^2$, safe deceleration 4.0\,m/s$^2$); an accepted change follows a fixed 2\,s smooth lateral profile. Lane-change eligibility is restricted to the designated target vehicles for each condition. Initial traffic, ego policy, scene, condition, and seed are matched across reactors.

Across 60 target opportunities per reactor and condition (two scenes, six policies, five seeds), the designated lane transitions are observed in every IDM+MOBIL target cell. LimSim records 60/60 front-target transitions and both targets in 60/60 both-condition runs; rear-target transitions occur in 58/60 opportunities, with the two absent transitions in OneVL/scene 044 (3/5 seeds). Neither reactor records an unintended transition in the no-change condition.

These counts (\cref{app:tab:lanechange_realization}) verify that the specified perturbations are represented in the response comparisons below.

\begin{table}[t]
\captionsetup{position=top,skip=3pt}
\caption{\textbf{Lane-change realization.} Counts aggregate two scenes, six policies, and five seeds. Front/rear denote BG3/BG5 eligibility; both reports BG3/BG5 transitions, and none counts unintended transitions.}
\label{app:tab:lanechange_realization}
\centering\small
\setlength{\tabcolsep}{2pt}
\begin{tabular*}{\linewidth}{@{\extracolsep{\fill}}lcccc@{}}
\toprule
\multicolumn{1}{c}{Reactor} & \multicolumn{1}{c}{Front} & \multicolumn{1}{c}{Rear} & \multicolumn{1}{c}{Both} & \multicolumn{1}{c}{None}\\
\midrule
LimSim & 60/60 & 58/60 & 60/60; 60/60 & 0/60\\
IDM+MOBIL & 60/60 & 60/60 & 60/60; 60/60 & 0/60\\
\bottomrule
\end{tabular*}
\end{table}

\subsection{Matched traffic response under lane changes}
For each reactor, the following summaries average the policy--rule paired difference equally over the eight scene--condition cells within each seed, then report the five-seed mean. \Cref{app:tab:lanechange_effects} reports fleet speed, low-speed and stop shares, acceleration/jerk RMS, and the two 2--4\,s CWT summaries. Their signs vary by policy and reactor. In the equal-cell view, mean-speed changes are negative for UniAD, DiffusionDrive, and OneVL, while WA-JEPA remains close to zero. Among policies with estimable CWT support, candidate-rate changes are negative in most cells and band-power changes are positive. LTF's fleet speed and low-speed estimates are retained in the table; its CWT entries are marked with a dash where no estimate is available.

\begin{table*}[t]
\captionsetup{position=top,skip=3pt}
\caption{\textbf{Lane-change fleet-response summaries.} Equal-cell policy-minus-rule differences, averaged over eight scene--condition cells within each seed and then across five seeds. Low-speed ($v<1$\,m/s) and stop ($v<0.1$\,m/s) shares are in percentage points (pp); acceleration and jerk are RMS differences. CWT rate is candidates per 100 effective vehicle-minutes; band power is m$^2$/s$^2$. A dash indicates no valid CWT estimate. Bold / underline: largest / second-largest signed value per reactor; ties share rank.}
\label{app:tab:lanechange_effects}
\centering\small
\setlength{\tabcolsep}{3.5pt}
\renewcommand{\arraystretch}{1.04}
\begin{tabular*}{\textwidth}{@{\extracolsep{\fill}}llrrrrrrr@{}}
\toprule
\multicolumn{1}{c}{Policy} & \multicolumn{1}{c}{Reactor} & \multicolumn{1}{c}{\shortstack[c]{$\Delta$ speed\\(m/s)}} & \multicolumn{1}{c}{\shortstack[c]{$\Delta$ low\\(pp)}} & \multicolumn{1}{c}{\shortstack[c]{$\Delta$ stop\\(pp)}} & \multicolumn{1}{c}{\shortstack[c]{$\Delta$ accel.\\(m/s$^2$)}} & \multicolumn{1}{c}{\shortstack[c]{$\Delta$ jerk\\(m/s$^3$)}} & \multicolumn{1}{c}{\shortstack[c]{$\Delta$ CWT\\rate}} & \multicolumn{1}{c}{\shortstack[c]{$\Delta$ band\\power}}\\
\midrule
\multicolumn{1}{c}{\multirow[c]{2}{*}{UniAD}} & LimSim & $-0.028$ & $-0.13$ & \underline{$0.00$} & $+0.011$ & $+0.024$ & $-59.33$ & $+0.001727$\\
 & IDM+MOBIL & $-0.029$ & \underline{$+0.64$} & $\mathbf{+0.45}$ & \underline{$+0.058$} & \underline{$+0.072$} & \underline{$-37.52$} & $\mathbf{+0.007380}$\\
\multicolumn{1}{c}{\multirow[c]{2}{*}{WA-JEPA}} & LimSim & \underline{$+0.005$} & $-0.11$ & \underline{$0.00$} & $-0.001$ & $-0.004$ & $-105.38$ & $+0.000015$\\
 & IDM+MOBIL & \underline{$+0.002$} & $-0.20$ & $0.00$ & $-0.001$ & $+0.000$ & $-47.32$ & $+0.000010$\\
\multicolumn{1}{c}{\multirow[c]{2}{*}{LTF}} & LimSim & $\mathbf{+0.006}$ & $0.00$ & \underline{$0.00$} & $+0.004$ & $-0.018$ & -- & --\\
 & IDM+MOBIL & $\mathbf{+0.004}$ & $0.00$ & $0.00$ & $+0.002$ & $+0.003$ & -- & --\\
\multicolumn{1}{c}{\multirow[c]{2}{*}{DiffusionDrive}} & LimSim & $-0.024$ & $\mathbf{+0.48}$ & \underline{$0.00$} & $\mathbf{+0.033}$ & $\mathbf{+0.049}$ & \underline{$-39.85$} & \underline{$+0.002313$}\\
 & IDM+MOBIL & $-0.021$ & $+0.50$ & \underline{$+0.29$} & $\mathbf{+0.059}$ & $+0.066$ & $-86.08$ & $+0.002076$\\
\multicolumn{1}{c}{\multirow[c]{2}{*}{OneVL}} & LimSim & $-0.021$ & \underline{$+0.43$} & $\mathbf{+0.22}$ & \underline{$+0.021$} & \underline{$+0.037$} & $\mathbf{-7.63}$ & $\mathbf{+0.005478}$\\
 & IDM+MOBIL & $-0.005$ & $\mathbf{+0.92}$ & $+0.20$ & $+0.031$ & $\mathbf{+0.084}$ & $\mathbf{+47.23}$ & \underline{$+0.003515$}\\
\bottomrule
\end{tabular*}
\end{table*}

The controller trace also records target selection for BG5 (\cref{app:fig:bg5leader}).

When the ego enters its longitudinal field, LimSim selects ego as BG5's leader on 593/773 (76.7\%) recorded updates for UniAD, compared with 90/740 (12.2\%) for the rule policy; IDM+MOBIL records 370/758 (48.8\%) and 10/735 (1.4\%), respectively.

\begin{figure*}[t]
\centering
\includegraphics[width=\textwidth]{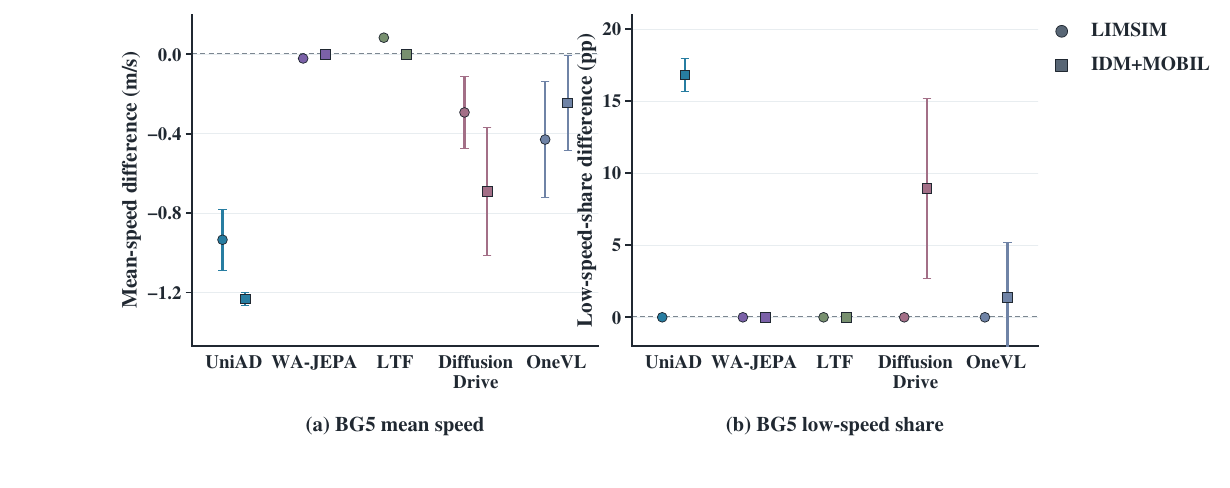}
\caption{\textbf{BG5 response when the rear vehicle is eligible to change lanes.} Policy-minus-rule paired differences use matched observations in scenes 044/090; points and bars show means and 95\% $t$ intervals across five seeds. Circles denote LimSim and squares IDM+MOBIL. Low-speed share uses $v<1$\,m/s and is reported in percentage points.}
\label{app:fig:bg5_rear}
\end{figure*}

The vehicle-specific rear condition reveals a clearer localized response. For BG5, UniAD's mean speed decreases by 0.934\,m/s under LimSim and 1.232\,m/s under IDM+MOBIL; under IDM+MOBIL its low-speed share increases by 16.8 percentage points (95\% seed interval [15.7, 18.0]). DiffusionDrive and OneVL also show lower BG5 mean speeds in both reactors, with magnitudes that differ across reactors; WA-JEPA's paired differences are near zero (\cref{app:fig:bg5_rear}). Thus the rear perturbation yields a measurable follower-level contrast, while the broader fleet and oscillation responses remain conditional on policy and reactor.

Together, the realization counts, matched fleet and follower measures, and CWT summaries show how the designated lane-change position and ego policy correspond to distinct background-traffic responses. The controlled matrix complements the ten-scene experiment by isolating front- and rear-vehicle lane changes.
\section{Targeted mechanism and analysis validation}
\label{app:ablations}
Four retained ablations test one background mechanism and three post-analysis choices (main-paper ablation table). Their role is to validate specific steps of the evidence chain.

\paragraph{Corridor geometry.}
ON/OFF probes share prescribed inputs. Corridor ON detects the side intrusion at 6.00\,s without sampled overlap; OFF misses it and overlaps at 6.75\,s. Separate candidate-route checks give 5/5 versus 0/5 responses, while ordinary following is preserved. This validates selective target geometry. 

\paragraph{Controller input isolation.}
At fixed common updates and 0.05/0.05 input/actual-response thresholds, full-output and isolated leader-speed alignment select different events. For IDM, policy/rule counts change from 3,597/1,541 to 2,130/170; Krauss changes from 4,106/1,231 to 3,927/841. Isolated IDM uses a 0.01\,m/s$^2$ magnitude gate. This distinguishes leader-speed contributions from simultaneous gap/follower changes; the ablation extractor remains distinct from the formal threshold grid. \Cref{app:tab:isolationdetail} retains all policy-specific counts, showing which observations change under that substitution.

\begin{table}[t]
\captionsetup{position=top,skip=3pt}
\caption{\textbf{Controller-input isolation.} Full/isolated alignment counts are policy/rule on fixed common updates; only the controller term changes. Full uses the ablation extractor.}
\label{app:tab:isolationdetail}
\centering\small
\renewcommand{\arraystretch}{0.85}
\setlength{\tabcolsep}{3pt}
\begin{tabular*}{\linewidth}{@{\extracolsep{\fill}}cccc@{}}
\toprule
Policy & Updates & Full & Isolated\\
\midrule
\multicolumn{4}{c}{\textbf{IDM}}\\
UniAD & 5891 & 469/312 & 209/44\\
WA-JEPA & 6862 & 1029/292 & 765/19\\
LTF & 2479 & 662/320 & 297/34\\
DiffusionDrive & 3489 & 758/314 & 446/40\\
OneVL & 3148 & 679/303 & 413/33\\
\midrule
\multicolumn{4}{c}{\textbf{Krauss}}\\
UniAD & 8664 & 1029/276 & 927/196\\
WA-JEPA & 9497 & 1416/219 & 1419/149\\
LTF & 3161 & 406/244 & 334/164\\
DiffusionDrive & 4851 & 742/254 & 764/174\\
OneVL & 4329 & 513/238 & 483/158\\
\bottomrule
\end{tabular*}

\end{table}

\paragraph{Collision segmentation.}
Keeping matched actors/times but including post-collision samples changes pooled speed difference from +0.0202 to $-0.1750$\,m/s, low-speed from +0.85 to +9.72\,pp, and stop from +0.61 to +8.93\,pp. These changes motivate separate ordinary/pre-collision and subsequent-burden reporting.

\paragraph{Exposure normalization.}
Candidate extraction and thresholds are unchanged. Four policies have fewer raw candidates than rule, but all five have higher exposure-normalized rates. LTF's count contrast is $-47$, while its rate contrast is +123.07 per 100 effective vehicle-minutes. The retained denominator measures scale-valid vehicle time, separating frequency from observation opportunity.

These checks support geometry, local response interpretation, time-phase separation, and oscillation normalization.

\section{Junction-blockage case}
\label{app:case}
\begin{figure}[t]
\centering
\includegraphics[width=.98\linewidth]{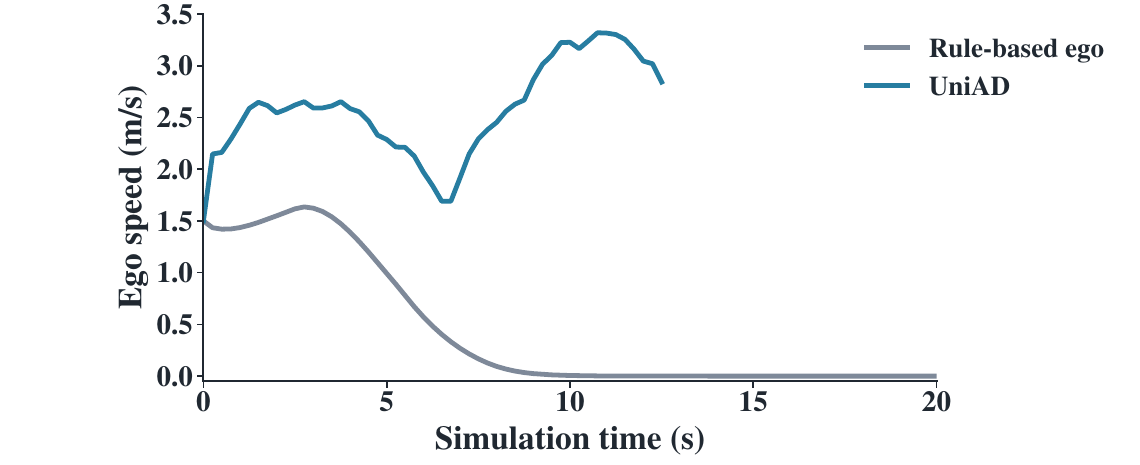}
\caption{\textbf{Ego speeds in the synchronized illustrated case.} Rule and UniAD ego speeds for SC-0051/high/Krauss, complementing the synchronized camera and BEV sequences.}
\label{app:fig:casespeed}
\end{figure}

\begin{figure*}[t]
\centering
\includegraphics[width=\textwidth]{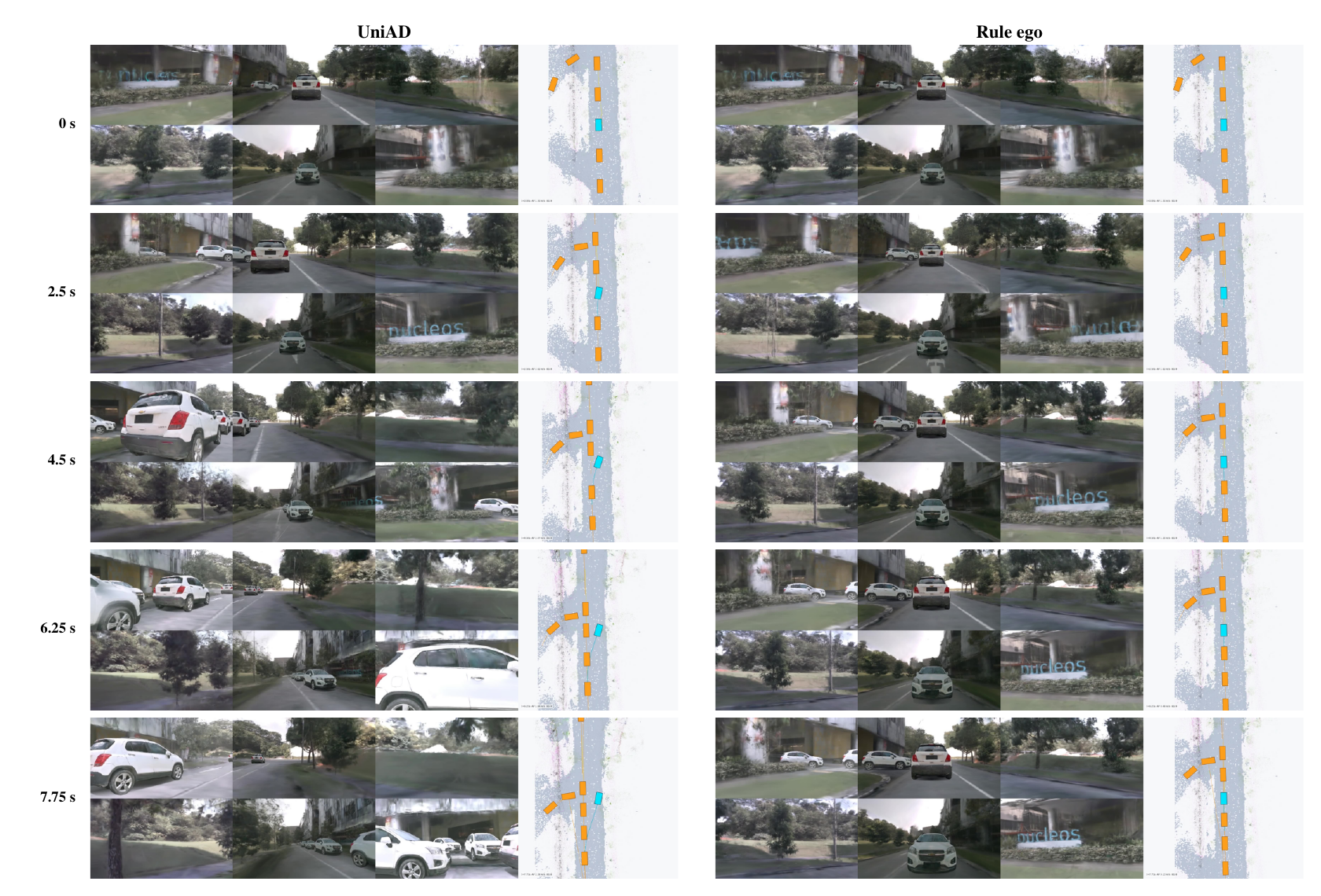}
\caption{\textbf{Synchronized six-camera and BEV sequences.} UniAD and the matched rule ego are shown side by side at the same five times, increasing downward. Each panel preserves the original video layout: front-left, front, front-right over back-right, back, back-left, with a simultaneous BEV to the right (cyan: ego; orange: background vehicles). Scene SC-0051, high pressure, Krauss, seed 11. The sequence ends at 7.75\,s, before the first footprint-outside-map frame at 8\,s in the illustrated UniAD run.}
\label{app:fig:case}
\end{figure*}

In SC-0051/high/Krauss, actors 1 and 7 stop together at 2.50\,s in all 30 policy--seed runs and remain stopped through the pre-collision/non-collision observation. The case compares ego responses to this shared blockage. Rule waits behind actor 0 in all five seeds; UniAD produces lateral bypass trajectories, with four non-collision runs and a collision at 12.50\,s in repetition B. The blocked pair remains stopped after non-collision bypasses. \Cref{app:fig:casespeed} compares the ego-speed trajectories, while \cref{app:fig:case} presents the synchronized camera and BEV observations for this case.

\paragraph{Following and trajectory interpretation.}
Saved-state reconstruction identifies actors 1 and 7 as mutual local-intrusion targets around 1.75\,s. Rule continues to follow actor 0; by 10\,s the reconstructed gap is about 2.89\,m, below its 3\,m standstill target. Its original-path longitudinal planner consequently waits, while UniAD can generate lateral motion around the queue. The synchronized illustrated sequence ends at 7.75\,s; its first footprint-outside-map frame occurs at 8\,s.

\paragraph{Five-seed audit.}
Road coverage uses a 0.2\,m grid, footprint sampling no coarser than 0.2\,m, and 0.2\,m Euclidean tolerance. UniAD repetitions C/E have no outside-map frames and approach the route end without collision. \Cref{app:tab:case} retains partial outside-map trajectories and the collision repetition. The example thus documents waiting/bypass behavior around an existing blockage; intersection recovery is tracked separately from ego progress.

\begin{table}[t]
\captionsetup{position=top,skip=3pt}
\caption{\textbf{Five-seed case audit.} End denotes saved observation end. Outside-map counts use the footprint and 0.2\,m map tolerance.}
\label{app:tab:case}
\centering\small
\renewcommand{\arraystretch}{0.85}
\setlength{\tabcolsep}{4pt}
\begin{tabular*}{\linewidth}{@{\extracolsep{\fill}}clcc@{}}
\toprule
\multicolumn{1}{c}{Repeat} & \multicolumn{1}{c}{UniAD event} & \multicolumn{1}{c}{End (s)} & \multicolumn{1}{c}{Outside-map frames}\\
\midrule
A & Non-collision & 12.50 & 19/51\\
B & Collision at 12.50 s & 27.50 & 79/111\\
C & Non-collision & 12.50 & 0/51\\
D & Non-collision & 12.25 & 14/50\\
E & Non-collision & 12.50 & 0/51\\
\bottomrule
\end{tabular*}
\end{table}

\section{Numerical archive and reproduction}
\label{app:reproduction}
The concise figures and tables above retain the supplemental evidence, including the two-reactor lane-change matrix. The numerical archive preserves the corresponding per-run and per-seed detail. It contains the 1,800-run index, all 300 rule configurations, exact initial states for all five seeds, SHA256-keyed routes, the 60 final configuration checks, 90 response-threshold cells, seed/condition intervals, complete class/policy/reactor and scene/policy results, the LimSim and IDM+MOBIL seven-vehicle matrices with lane-change/follower/CWT/post-collision records, and four ablation source tables. The 90-configuration library audit is stored as an earlier static snapshot, separate from final layouts.

The \texttt{supplement\_code} directory contains the metric/CWT, controller-response, threshold, uncertainty/burden, and ablation scripts. An independent finite-kernel check across 41 scales gives maximum power error below $6\times10^{-16}$ with identical valid-sample masks. Automated checks cover the run index, 60 final configuration snapshots, 90-cell response grid, and pooled/seed CWT values. Printed numbers are rounded; CSVs retain full precision, with table/figure mappings and manifests included in the archive.

\paragraph{Reproduction order.}
First, use the locked run index to select the saved policy/rule pair and its configuration and route fingerprints. Second, reconstruct trajectory kinematics and join common observations; process controller updates separately from trajectory-derived acceleration. Third, transform each unique vehicle phase once, estimate the shared rule thresholds, and aggregate candidate counts, valid exposure, and integrated power. Finally, compute paired fleet seed means, CWT seed-block intervals, and common-time post-collision burdens using their own denominators. This order reproduces the four response levels without duplicating the shared rule trajectories across policy pairs.

{\small
\renewcommand{\refname}{Supplementary References}

}

\end{document}